%% file: main.tex
\documentclass{article}
\usepackage{microtype}
\usepackage{graphicx}
\usepackage{booktabs}
\usepackage{hyperref}
\usepackage{xurl}

\usepackage[preprint]{icml2027}\hypersetup{pdfsubject={}}
\usepackage{amsmath}
\usepackage{amssymb}
\usepackage{amsthm}
\theoremstyle{plain}

\PassOptionsToPackage{disable}{todonotes}
\input{preamble}
\newcommand{\Description}[1]{}
\input{numbers-w7}
\input{numbers-theory}

\icmltitlerunning{Rescaling Removes Most of the Rounded-Loss Advantage of Training Under NVFP4}

\begin{document}

\twocolumn[
\icmltitle{Rescaling Without Changing Predictions Removes Most of the\texorpdfstring{\\}{ }Rounded-Loss Advantage of Training Under NVFP4}
\begin{icmlauthorlist}
\icmlauthor{Harvey Dam}{utah}
\icmlauthor{Vinu Joseph}{nvidia}
\icmlauthor{Ganesh Gopalakrishnan}{utah}
\end{icmlauthorlist}
\icmlaffiliation{utah}{Kahlert School of Computing, University of Utah, Salt Lake City, USA}
\icmlaffiliation{nvidia}{NVIDIA}
\icmlcorrespondingauthor{Harvey Dam}{\mbox{harvey.dam@utah.edu}}
\icmlkeywords{low-precision training, NVFP4, block-scaled formats, post-training quantization, quantization-aware training, rescaling symmetry, language models}
\vskip 0.3in
]

\printAffiliationsAndNotice{}

\begin{abstract}
\input{abstract}
\end{abstract}

\begin{figure}[t]
\centering
\input{figures/claim_fig}
\input{claim_caption}
\label{fig:claim}
\end{figure}

\input{intro}
\input{setup}
\input{theory}
\input{results}
\input{related}
\input{limits}
\input{conclusion}

\section*{Acknowledgements}
This work was supported in part by the National Science Foundation under award 2446084.

\section*{Impact Statement}
This paper presents work whose goal is to advance the field of machine learning. We do not anticipate any direct societal consequences of our work.

\bibliographystyle{icml2027}
\bibliography{references}

\newpage
\appendix
\onecolumn
\input{app-derivations}
\input{app-setup}
\input{app-decomp}
\input{app-routes}
\input{app-related}

\end{document}

%% file: preamble.tex
\usepackage{amsmath}
\usepackage{booktabs}
\usepackage{xspace}
\usepackage{graphicx}
\graphicspath{{figures/}}
\usepackage{tikz}
\usetikzlibrary{arrows.meta,positioning,calc,decorations.pathreplacing}
\definecolor{wongsky}{HTML}{56B4E9}
\definecolor{wonggreen}{HTML}{009E73}
\definecolor{wongvermilion}{HTML}{D55E00}
\definecolor{vizblue}{HTML}{257DE0}   %
\definecolor{vizorange}{HTML}{F47230} %
\definecolor{vizblock}{HTML}{008A17}  %
\definecolor{vizrow}{HTML}{EE7FAC}    %

\newcommand{\tnum}[1]{#1}
\usepackage{todonotes}

%% file: numbers-w7.tex
\newcommand{\factWsPoolN}{8}  %
\newcommand{\factWsNBAhead}{5}  %
\newcommand{\factWsNAAhead}{3}  %
\newcommand{\factWsPoolMean}{$-$0.0021}  %
\newcommand{\factWsPoolSd}{0.0075}  %
\newcommand{\factWsPoolT}{$-$0.77}  %
\newcommand{\factWsPoolP}{0.46}  %
\newcommand{\factWsPoolCiLo}{$-$0.008}  %
\newcommand{\factWsPoolCiHi}{$+$0.004}  %
\newcommand{\factWsDMin}{$-$0.0117}  %
\newcommand{\factWsDMax}{$+$0.0097}  %
\newcommand{\factWsFortyEightMSpreadB}{0.0129}  %
\newcommand{\factWsPenShareMin}{34}  %
\newcommand{\factWsPenShareMax}{42}  %
\newcommand{\factWsCleanGapMin}{0.020}  %
\newcommand{\factWsCleanGapMax}{0.060}  %
\newcommand{\factWsPenDropMin}{0.032}  %
\newcommand{\factWsPenDropMax}{0.058}  %
\newcommand{\factWsFortyEightMARateTwo}{3.6872}  %
\newcommand{\factWsFortyEightMARateFour}{3.6757}  %
\newcommand{\factWsFortyEightMARateEight}{3.7212}  %
\newcommand{\factWsRerunFortyEightM}{0.0090}  %
\newcommand{\factWsChainN}{7}  %
\newcommand{\factWsChainDMin}{$+$0.0003}  %
\newcommand{\factWsChainDMax}{$+$0.0107}  %
\newcommand{\factWsChainMean}{$+$0.0052}  %
\newcommand{\factWsChainT}{3.75}  %
\newcommand{\factWsChainP}{0.010}  %
\newcommand{\factWsChainCiLo}{$+$0.0018}  %
\newcommand{\factWsChainCiHi}{$+$0.0085}  %
\newcommand{\factWsScaleGainMatchedN}{5}  %
\newcommand{\factWsScaleGainMean}{0.0089}  %
\newcommand{\factWsScaleGainP}{0.002}  %
\newcommand{\factWsFortyEightMACleanRateTwo}{3.6021}  %
\newcommand{\factWsFortyEightMACleanRateFour}{3.5929}  %
\newcommand{\factWsFortyEightMACleanRateEight}{3.6254}  %
\newcommand{\factWsPairsHwDiffN}{three}  %
\newcommand{\factWsGqMean}{$+$0.0114}  %
\newcommand{\factWsGqT}{$+$4.19}  %
\newcommand{\factWsGqP}{0.0041}  %
\newcommand{\factWsGqCiLo}{$+$0.005}  %
\newcommand{\factWsGqCiHi}{$+$0.018}  %
\newcommand{\factWsGqNAAhead}{7}  %
\newcommand{\factWsGqGainAMin}{0.0090}  %
\newcommand{\factWsGqGainAMax}{0.0210}  %
\newcommand{\factWsGqLossBMin}{0.0034}  %
\newcommand{\factWsGqLossBMax}{0.0058}  %
\newcommand{\factWsGqBothMean}{$+$0.0160}  %
\newcommand{\factWsGqBothP}{0.0008}  %
\newcommand{\factWsPoolEqMargin}{0.01}  %
\newcommand{\factWsPoolCiNinetyLo}{$-$0.0071}  %
\newcommand{\factWsPoolCiNinetyHi}{$+$0.0030}  %
\newcommand{\factWsPoolEqP}{0.010}  %
\newcommand{\factWsSeedZeroMean}{$-$0.0090}  %
\newcommand{\factWsOtherSeedsMean}{$+$0.0021}  %
\newcommand{\factWsOtherSeedsN}{five}  %
\newcommand{\factWsOtherSeedsP}{0.48}  %
\newcommand{\factWsDropMean}{$-$0.0037}  %
\newcommand{\factWsDropP}{0.17}  %
\newcommand{\factWsMatchedPairsN}{two}  %
\newcommand{\factWsBuildElevenN}{three}  %
\newcommand{\factWsBuildElevenMean}{$+$0.0025}  %
\newcommand{\factWsBuildOtherMean}{$-$0.0048}  %

%% file: numbers-theory.tex
\newcommand{\factThNPairs}{9}  %
\newcommand{\factThNShort}{7}  %
\newcommand{\factThProbeTokens}{131072}  %
\newcommand{\factThDecBalanceMin}{0.0086}  %
\newcommand{\factThDecBalanceMax}{0.0257}  %
\newcommand{\factThDecBalanceShareMin}{12}  %
\newcommand{\factThDecBalanceShareMax}{27}  %
\newcommand{\factThDecPlacementMin}{0.0074}  %
\newcommand{\factThDecPlacementMax}{0.0194}  %
\newcommand{\factThDecPlacementShareMin}{1.38}  %
\newcommand{\factThDecPlacementShareMax}{1.63}  %
\newcommand{\factThDecNetShortMin}{$+$0.0105}  %
\newcommand{\factThDecNetShortMax}{$+$0.0350}  %
\newcommand{\factThDecPenRatioCommonMin}{0.56}  %
\newcommand{\factThDecPenRatioCommonMax}{0.74}  %
\newcommand{\factThDecPenRatioTrainedMin}{0.31}  %
\newcommand{\factThDecPenRatioTrainedMax}{0.40}  %
\newcommand{\factThDecNetPositiveN}{8}  %
\newcommand{\factThDecAfterBalanceShortMagMin}{0.0008}  %
\newcommand{\factThDecAfterBalanceShortMagMax}{0.0209}  %
\newcommand{\factThDecAfterBalanceLongMagMin}{0.0053}  %
\newcommand{\factThDecAfterBalanceLongMagMax}{0.0230}  %
\newcommand{\factThDecUnroundedMoveMax}{0.00011}  %
\newcommand{\factThDecNetShortTMean}{$+$0.0228}  %
\newcommand{\factThDecNetShortTCiLo}{$+$0.0147}  %
\newcommand{\factThDecNetShortTCiHi}{$+$0.0309}  %
\newcommand{\factThDecNetShortTP}{2.3\times10^{-4}}  %
\newcommand{\factThDecBalanceTMean}{$+$0.0146}  %
\newcommand{\factThDecBalanceTCiLo}{$+$0.0098}  %
\newcommand{\factThDecBalanceTCiHi}{$+$0.0194}  %
\newcommand{\factThDecPlacementTMean}{$+$0.0147}  %
\newcommand{\factThDecPlacementTCiLo}{$+$0.0114}  %
\newcommand{\factThDecPlacementTCiHi}{$+$0.0180}  %
\newcommand{\factThDecPriceShortMin}{1.9}  %
\newcommand{\factThDecPriceShortMax}{3.1}  %
\newcommand{\factThDecPriceLongMin}{0.89}  %
\newcommand{\factThDecPriceLongMax}{1.33}  %
\newcommand{\factThDecPriceAboveOneN}{8}  %
\newcommand{\factThExLongTwoNet}{$+$0.0140}  %
\newcommand{\factThLongSteps}{5{,}531}  %
\newcommand{\factThLongMicro}{16}  %
\newcommand{\factThLongRunsN}{6}  %
\newcommand{\factThCalWindows}{32}  %
\newcommand{\factThProbeWindows}{128}  %
\newcommand{\factThBodyNetShortMin}{$+$0.0032}  %
\newcommand{\factThBodyNetShortMax}{$+$0.0264}  %
\newcommand{\factThBodyNetLongMin}{$-$0.0164}  %
\newcommand{\factThBodyNetLongMax}{$+$0.0020}  %
\newcommand{\factThBodyNetPositiveN}{8}  %
\newcommand{\factThBodyBalanceMin}{0.0063}  %
\newcommand{\factThBodyBalanceMax}{0.0190}  %
\newcommand{\factThBodyPlacementMin}{0.0046}  %
\newcommand{\factThBodyPlacementMax}{0.0134}  %
\newcommand{\factThBodyPenRatioCommonMin}{0.48}  %
\newcommand{\factThBodyPenRatioCommonMax}{0.63}  %
\newcommand{\factThLeadN}{6}  %
\newcommand{\factThLeadOverN}{5}  %
\newcommand{\factThLeadLongSharePct}{90}  %
\newcommand{\factThLeadLongShareBodyPct}{66}  %
\newcommand{\factThCsNetMin}{$+$0.0192}  %
\newcommand{\factThCsNetMax}{$+$0.0397}  %
\newcommand{\factThCsPlacementMin}{0.0063}  %
\newcommand{\factThCsPlacementMax}{0.0172}  %
\newcommand{\factThCsN}{7}  %
\newcommand{\factThAllModelsN}{18}  %
\newcommand{\factThExShortSA}{3.737}  %
\newcommand{\factThExShortSAp}{3.722}  %
\newcommand{\factThExShortSBp}{3.743}  %
\newcommand{\factThExShortSB}{3.723}  %
\newcommand{\factThExLongSA}{3.561}  %
\newcommand{\factThExLongSAp}{3.535}  %
\newcommand{\factThExLongSBp}{3.530}  %
\newcommand{\factThExLongSB}{3.512}  %
\newcommand{\factThExLongNet}{$-$0.0049}  %
\newcommand{\factThRescaleReproMax}{0.0033}  %
\newcommand{\factThRescaleReproN}{12}  %
\newcommand{\factThDoseEighthNet}{$-$0.0062}  %
\newcommand{\factThDoseEighthPrice}{0.37}  %
\newcommand{\factThDoseHalfNet}{$-$0.0112}  %
\newcommand{\factThDoseHalfPrice}{0.62}  %
\newcommand{\factThDoseFullNet}{$-$0.0049}  %
\newcommand{\factThDoseFullPrice}{0.89}  %
\newcommand{\factThDoseMarginalHalfFull}{1.39}  %
\newcommand{\factThEvZeroServed}{3.5046}  %
\newcommand{\factThEvEighthServed}{3.4646}  %
\newcommand{\factThEvHalfServed}{3.4534}  %
\newcommand{\factThEvFullServed}{3.4584}  %
\newcommand{\factThEvEighthRemovedPct}{52}  %
\newcommand{\factThEvEighthCostPct}{14}  %
\newcommand{\factThEvHalfRemovedPct}{76}  %
\newcommand{\factThEvHalfCostPct}{38}  %
\newcommand{\factThEvLongDMag}{0.0462}  %
\newcommand{\factThEvLongDTwoMag}{0.0333}  %
\newcommand{\factThEvMarginalHalfFull}{1.23}  %
\newcommand{\factThMechTokens}{32768}  %
\newcommand{\factThMechRFallPctMin}{15}  %
\newcommand{\factThMechRFallPctMax}{24}  %
\newcommand{\factThMechKappaMovePctMax}{3.2}  %
\newcommand{\factThMechRRescaledOverPartnerMin}{0.87}  %
\newcommand{\factThMechRRescaledOverPartnerMax}{1.08}  %
\newcommand{\factThMechRPartnerFallPctMin}{13}  %
\newcommand{\factThMechRPartnerFallPctMax}{22}  %
\newcommand{\factThMechPhiFallPctMin}{16}  %
\newcommand{\factThMechPhiFallPctMax}{33}  %
\newcommand{\factThMechRhoPartnerOverRescaledMin}{0.70}  %
\newcommand{\factThMechRhoPartnerOverRescaledMax}{0.91}  %
\newcommand{\factThMechRhoPartnerOverTrainedMin}{0.55}  %
\newcommand{\factThMechRhoPartnerOverTrainedMax}{0.71}  %
\newcommand{\factThMechRFallPartnerPctMin}{4}  %
\newcommand{\factThMechRFallPartnerPctMax}{9}  %
\newcommand{\factThMechCheckMin}{1.002}  %
\newcommand{\factThMechCheckMax}{1.019}  %
\newcommand{\factThMechCheckN}{20}  %
\newcommand{\factThJitNSixteen}{8}  %
\newcommand{\factThJitNB}{17}  %
\newcommand{\factThJitShareSixteenMin}{0.96}  %
\newcommand{\factThJitShareSixteenMax}{1.06}  %
\newcommand{\factThJitShareBMin}{0.17}  %
\newcommand{\factThJitShareBMax}{0.32}  %
\newcommand{\factThJitShareBFiveMin}{0.49}  %
\newcommand{\factThJitShareBFiveMax}{0.62}  %
\newcommand{\factThJitWRiseBMin}{1.6}  %
\newcommand{\factThJitWRiseBMax}{3.4}  %
\newcommand{\factThJitWRiseSixteenMin}{0.93}  %
\newcommand{\factThJitWRiseSixteenMax}{1.04}  %
\newcommand{\factThJitBothRiseBMin}{1.19}  %
\newcommand{\factThJitBothRiseBMax}{1.52}  %
\newcommand{\factThJitBothRiseSixteenMin}{0.97}  %
\newcommand{\factThJitBothRiseSixteenMax}{1.03}  %
\newcommand{\factThJitUnroundedMove}{0.00012}  %
\newcommand{\factThJitDFiveShiftMin}{0.0046}  %
\newcommand{\factThJitDFiveShiftMax}{0.0158}  %
\newcommand{\factThEvalDGapMax}{0.0066}  %
\newcommand{\factThEvalSGapMax}{0.065}  %
\newcommand{\factThLeadFourN}{7}  %
\newcommand{\factThTolParamSharePctMin}{36}  %
\newcommand{\factThTolParamSharePctMax}{57}  %
\newcommand{\factThCalNetMoveMax}{0.0047}  %
\newcommand{\factThCalNetPairsN}{5}  %
\newcommand{\factThExLongNetEvalWin}{$-$0.0014}  %
\newcommand{\factThShortMarginBelowReproN}{3}  %
\newcommand{\factThHeadBalanceSharePctMin}{17}  %
\newcommand{\factThHeadBalanceSharePctMax}{33}  %
\newcommand{\factThHeadPlacementSharePctMin}{22}  %
\newcommand{\factThHeadPlacementSharePctMax}{41}  %
\newcommand{\factThFoRemovedPctMin}{61}  %
\newcommand{\factThFoRemovedPctMax}{76}  %
\newcommand{\factThJitHalfVarFiveMin}{0.87}  %
\newcommand{\factThJitHalfVarFiveMax}{1.04}  %
\newcommand{\factThJitShiftTMean}{$+$0.0083}  %
\newcommand{\factThJitShiftTCiLo}{$+$0.0048}  %
\newcommand{\factThJitShiftTCiHi}{$+$0.0117}  %
\newcommand{\factThJitDFiveFlipN}{3}  %
\newcommand{\factThJitSixteenMoveMin}{$-$0.0018}  %
\newcommand{\factThJitSixteenMoveMax}{$+$0.0022}  %
\newcommand{\factThJitLongDZero}{$-$0.0488}  %
\newcommand{\factThJitLongDFive}{$-$0.0329}  %
\newcommand{\factThNetSeedSdFortyEight}{0.0077}  %
\newcommand{\factThNetSeedSdOneFourteen}{0.0086}  %
\newcommand{\factThRxStepPct}{1}  %
\newcommand{\factThRxKlMin}{0.024}  %
\newcommand{\factThRxKlMax}{0.039}  %
\newcommand{\factThRxExcessMin}{0.0050}  %
\newcommand{\factThRxExcessMax}{0.0152}  %
\newcommand{\factThRxRhoBBeforeMin}{0.17}  %
\newcommand{\factThRxRhoBBeforeMax}{0.29}  %
\newcommand{\factThRxRhoBAfterMin}{0.84}  %
\newcommand{\factThRxServedRiseBMin}{0.0055}  %
\newcommand{\factThRxServedRiseBMax}{0.0266}  %
\newcommand{\factThRxServedMoveAMag}{0.0050}  %
\newcommand{\factThRxRhoBPrimeBeforeMin}{0.72}  %
\newcommand{\factThRxRhoBPrimeBeforeMax}{0.80}  %
\newcommand{\factThRxNetShortMin}{$+$0.0064}  %
\newcommand{\factThRxNetShortMax}{$+$0.0336}  %
\newcommand{\factThRxPriceShortMin}{1.8}  %
\newcommand{\factThRxPriceShortMax}{3.5}  %
\newcommand{\factThRxLongNet}{$-$0.0039}  %
\newcommand{\factThRxLongTwoNet}{$+$0.0145}  %
\newcommand{\factThRxLeadN}{4}  %
\newcommand{\factThRxLeadLostN}{3}  %
\newcommand{\factThRxQPairN}{4}  %
\newcommand{\factThRxQShortN}{3}  %
\newcommand{\factThRxQStepMult}{4}  %
\newcommand{\factThRxQNetShortMin}{$+$0.0052}  %
\newcommand{\factThRxQNetShortMax}{$+$0.0162}  %
\newcommand{\factThRxQLeadN}{3}  %
\newcommand{\factThRxQLeadLostN}{1}  %
\newcommand{\factThTolSecondMin}{0.72}  %
\newcommand{\factThTolSecondMax}{0.85}  %
\newcommand{\factThRateNetLow}{$+$0.0209}  %
\newcommand{\factThRateNetHigh}{$+$0.0022}  %
\newcommand{\factThMxFourNet}{$+$0.0033}  %
\newcommand{\factThMxFourLead}{$-$0.0653}  %
\newcommand{\factThMxTwoNet}{$-$0.0308}  %
\newcommand{\factThMxTwoLead}{$-$0.0613}  %
\newcommand{\factThMxFoResidualFour}{$-$0.0825}  %
\newcommand{\factThMxFoResidualTwo}{$-$0.0681}  %
\newcommand{\factThMxRhoBFour}{$-$0.64}  %
\newcommand{\factThMxRhoBTwo}{$-$0.54}  %
\newcommand{\factThFoResidualMin}{$-$0.0126}  %
\newcommand{\factThFoResidualMax}{$-$0.0046}  %
\newcommand{\factThFoBelowNetN}{8}  %
\newcommand{\factThExLongFoResidual}{$-$0.0126}  %
\newcommand{\factThDoseEighthFo}{$+$0.0040}  %
\newcommand{\factThDoseHalfFo}{$-$0.0028}  %
\newcommand{\factThMxScaleChangedPct}{11}  %
\newcommand{\factThNvScaleChangedPctMin}{94}  %
\newcommand{\factThNvScaleChangedPctMax}{97}  %
\newcommand{\factThMxCodeChangedPctMin}{22}  %
\newcommand{\factThNvCodeChangedPctMin}{20}  %
\newcommand{\factThNvCodeChangedPctMax}{21}  %
\newcommand{\factThShiftScaleChangedPctMin}{41}  %
\newcommand{\factThShiftScaleChangedPctMax}{48}  %
\newcommand{\factThShiftNetFourMin}{$+$0.0199}  %
\newcommand{\factThShiftNetFourMax}{$+$0.0366}  %
\newcommand{\factThShiftNetTwoMin}{$-$0.0034}  %
\newcommand{\factThShiftNetTwoMax}{$-$0.0010}  %
\newcommand{\factThShiftResidualMin}{$-$0.0667}  %
\newcommand{\factThShiftResidualMax}{$-$0.0313}  %
\newcommand{\factThShiftNvMove}{0.0002}  %
\newcommand{\factThSNet}{$+$0.0296}  %
\newcommand{\factThSLead}{$-$0.0159}  %
\newcommand{\factThSBalance}{0.0265}  %
\newcommand{\factThSPlacement}{0.0191}  %
\newcommand{\factThSPrice}{1.94}  %
\newcommand{\factThSFoResidual}{$-$0.0105}  %
\newcommand{\factThSRhoBPrime}{0.77}  %
\newcommand{\factThSRhoB}{0.22}  %
\newcommand{\factThSScaleChangedPct}{94}  %
\newcommand{\factThSBalanceSharePct}{24}  %
\newcommand{\factThInvSigma}{0.3}  %
\newcommand{\factThInvRatioSdMax}{0.0006}  %
\newcommand{\factThInvServedMoveMax}{0.0005}  %
\newcommand{\factThMaxRxNetShortMin}{$+$0.0030}  %
\newcommand{\factThGqLongDMag}{0.0186}  %
\newcommand{\factThGqLongGainA}{0.0285}  %
\newcommand{\factThGqLongLossB}{0.0060}  %

%% file: abstract.tex
A language model to be served in a block-scaled format, in which a block of numbers shares one scale, can be trained in a wider format that scales each number by its own exponent and rounded afterwards, or trained with the rounding in its forward pass; the second route is expected to give the lower loss after rounding, the served loss, because the model learns a function that tolerates the rounding. We show that for NVIDIA's NVFP4 most of the format-trained model's advantage lies in how the model is stored, not in the predictions it makes. Before rounding, a transformer makes the same predictions when the scale of a hidden coordinate moves between the layer that writes it and the layer that reads it. One such rescaling, set by a SmoothQuant-style balancing rule for both models of a matched pair, lowers the served loss of the model rounded afterwards, whose scales are unbalanced for the block format, and raises that of the format-trained model, whose weights, trained under the rounding, sit where rounding them costs unusually little loss. Afterwards the format-trained model serves the higher loss in \factThDecNetPositiveN{} of \factThNPairs{} pairs: it still tolerates rounding better, but that tolerance costs more loss before rounding than it saves after; in the ninth, one of the two trained longest, the rescaling removes \factThLeadLongSharePct\% of its lead. Comparisons of the two routes therefore also measure each model's scale balance and weight placement, and should rescale both models before attributing a difference to the function.

%% file: figures/claim_fig.tex
\begin{tikzpicture}[font=\footnotesize, head/.style={font=\footnotesize\bfseries, anchor=west, inner sep=1pt}, lab/.style={font=\footnotesize, inner sep=1pt, fill=white}, tick/.style={font=\scriptsize, anchor=north, inner sep=1pt}]
  \begin{scope}[yshift=2.35cm]
  \node[head] at (-0.05,1.72) {(a)};
  \draw[black!55] (0.00,0) -- (7.60,0);
  \draw[black!55] (3.027,-0.05) -- (3.027,0.05);
  \node[tick] at (3.027,-0.08) {3.73};
  \draw[black!55] (6.069,-0.05) -- (6.069,0.05);
  \node[tick] at (6.069,-0.08) {3.74};
  \draw[densely dotted, black!60] (0.735,0) -- (0.735,1.02);
  \draw[densely dotted, black!60] (6.865,0) -- (6.865,0.36);
  \draw[-{Stealth[length=5pt]}, line width=1.3pt, vizblock] (5.168,1.02) -- (0.735,1.02);
  \fill[white, draw=black!70, line width=0.7pt] (5.168,1.02) circle (2.2pt);
  \node[lab, anchor=south] at (2.952,1.09) {16-bit model: $-$0.0146};
  \draw[-{Stealth[length=5pt]}, line width=1.3pt, vizblue] (0.968,0.36) -- (6.865,0.36);
  \fill[vizblue, draw=white, line width=0.4pt] (0.898,0.29) rectangle (1.038,0.43);
  \node[lab, anchor=south] at (3.916,0.43) {NVFP4-trained model: $+$0.0194};
  \end{scope}
  \begin{scope}[yshift=0.00cm]
  \node[head] at (-0.05,1.72) {(b)};
  \draw[black!55] (0.00,0) -- (7.60,0);
  \draw[black!55] (0.480,-0.05) -- (0.480,0.05);
  \draw[black!55] (1.736,-0.05) -- (1.736,0.05);
  \node[tick] at (1.736,-0.08) {3.52};
  \draw[black!55] (2.993,-0.05) -- (2.993,0.05);
  \draw[black!55] (4.250,-0.05) -- (4.250,0.05);
  \node[tick] at (4.250,-0.08) {3.54};
  \draw[black!55] (5.506,-0.05) -- (5.506,0.05);
  \draw[black!55] (6.763,-0.05) -- (6.763,0.05);
  \node[tick] at (6.763,-0.08) {3.56};
  \draw[densely dotted, black!60] (3.631,0) -- (3.631,1.02);
  \draw[densely dotted, black!60] (3.014,0) -- (3.014,0.36);
  \draw[-{Stealth[length=5pt]}, line width=1.3pt, vizblock] (6.865,1.02) -- (3.631,1.02);
  \fill[white, draw=black!70, line width=0.7pt] (6.865,1.02) circle (2.2pt);
  \node[lab, anchor=south] at (5.248,1.09) {16-bit model: $-$0.0257};
  \draw[-{Stealth[length=5pt]}, line width=1.3pt, vizblue] (0.735,0.36) -- (3.014,0.36);
  \fill[vizblue, draw=white, line width=0.4pt] (0.665,0.29) rectangle (0.805,0.43);
  \node[lab, anchor=south] at (1.875,0.43) {NVFP4-trained model: $+$0.0181};
  \end{scope}
  \node[lab, anchor=north] at (3.8,-0.42) {served loss in NVFP4 (nats)};
\end{tikzpicture}

%% file: claim_caption.tex
\caption{One rescaling that leaves unrounded predictions unchanged lowers the served loss of a 16-bit model and raises that of its NVFP4-trained partner (48M parameters; (a) 20 and (b) 60 training tokens per parameter). Arrows run from each model as trained to the same model after the rescaling of Section~\ref{sec:decomp}; labels give the change in nats.}
\Description{Two horizontal number lines of served loss, one above the other. On the upper line (20 tokens per parameter) the 16-bit model moves from \factThExShortSA{} to \factThExShortSAp{} and the NVFP4-trained model from \factThExShortSB{} to \factThExShortSBp. On the lower line (60 tokens per parameter) the 16-bit model moves from \factThExLongSA{} to \factThExLongSAp{} and the NVFP4-trained model from \factThExLongSB{} to \factThExLongSBp.}

%% file: intro.tex
\section{Introduction}
\label{sec:intro}

Accelerators now multiply 4-bit block-scaled numbers natively~\citep{panferov2025quartet}: a block of numbers shares one scale, whereas the wider formats in which models are trained, such as bfloat16, give each number its own exponent. NVIDIA's 4-bit floating-point format (NVFP4) is the one in which large language models have been pretrained on such accelerators~\citep{nvidia2025pretraining}. Two ways to reach a block-scaled format are to train in a wider format and round the trained model, or to train with the rounding in the forward pass so that the model learns under the noise it will be served with.

The second route is expected to serve the lower loss, and the reason given is that the model learns to tolerate the rounding. Kumar et al.\ describe ``the intuition that models are robustified to PTQ noise to the extent they were trained with similar noise''~\citep{kumar2024scaling}, and the authors of BitNet write that, compared with rounding afterwards, training under the format ``typically results in better accuracy, as the model is trained to account for the reduced precision from the beginning''~\citep{wang2023bitnet}. At 4 bits four direct comparisons agree~\citep{chitsaz2024exploring,panferov2025quartet,vlassis2025,xu2026qatfactory}, two find rounding afterwards ahead in some settings~\citep{liu2025paretoq,wang2026trace}, and a comparison with quantization-aware fine-tuning finds it of little benefit in NVFP4 and of consistent benefit in MXFP4~\citep{egiazarian2026bridging}; Appendix~\ref{app:related} gives our readings. On this account the two trained models differ as functions: one maps tokens to predictions in a way that survives rounding, and the other does not.

A model's served loss is not a property of its function alone. A transformer computes the same function when the scale of a hidden coordinate is moved between the layer that writes the coordinate and the layer that reads it, and a rounded model's loss changes under such a move. Post-training methods use this freedom, from cross-layer equalization in integer convolutional networks~\citep{nagel2019dfq} to diagonal scaling in the style of SmoothQuant~\citep{xiao2023smoothquant}, which OSFP4 optimizes for NVFP4's error~\citep{bendavid2026osfp4}. Models trained under a quantizer have been found fragile to changes in how they are rounded: \citet{shkolnik2020robust} find that ``a slight change of 2\% in the quantization step results in a dramatic drop in accuracy'' of integer convolutional networks, and in language models trained under a quantizer with a fitted block transform, replacing the transform late in training lowers the layers' rounding error but raises the loss~\citep{anonymous2026twist}. We found no work that applies one function-preserving rescaling to a format-trained model and to a model trained on the same data in a wider format to split the format-trained model's lead between the function and the parameters that store it.

We train pairs of language models that share architecture, data order, seed and learning rate, one in bfloat16 (the 16-bit model) and one with NVFP4 in the forward pass (the format-trained model; Section~\ref{sec:setup}; in all but \factWsMatchedPairsN{} of the eight pairs at 5 to 20 tokens per parameter the two runs also differ in GPU model, micro-batch or PyTorch build), and put both models of each pair through one rescaling that leaves their unrounded predictions unchanged. \textbf{We show that most of the advantage in served loss of a model trained under NVFP4 lies in how the model is stored, not in the predictions it makes.} The rescaling lowers the served loss of the 16-bit model and raises that of the format-trained model in every pair (Figure~\ref{fig:claim}). After it, the format-trained model serves the higher loss in \factThDecNetPositiveN{} of \factThNPairs{} pairs; in the ninth, one of the two trained longest, the rescaling removes \factThLeadLongSharePct\% of its lead. The served difference of a pair splits into three parts (Section~\ref{sec:decomp}):

\begin{itemize}
\item \emph{Balance, which a 16-bit model lacks and a rescaling gives it} (Section~\ref{sec:parts}). The rescaling removes \factThDecBalanceShareMin\% to \factThDecBalanceShareMax\% of the 16-bit model's rounding penalty.
\item \emph{Placement, which a format-trained model holds and a rescaling takes away} (Section~\ref{sec:parts}). Rounding the weights of a 16-bit model adds about the loss expected when the rounding error is unrelated to the loss gradient, half the variance it causes in the log-probabilities. Rounding those of a format-trained model adds \factThJitShareBMin{} to \factThJitShareBMax{} of that, and \factThJitShareBFiveMin{} to \factThJitShareBFiveMax{} after random factors of about 5\% that leave its predictions unchanged.
\item \emph{The functions, which trade tolerance for loss} (Section~\ref{sec:net}). With both models rescaled, the format-trained model's penalty is \factThDecPenRatioCommonMin{} to \factThDecPenRatioCommonMax{} of the 16-bit model's, against \factThDecPenRatioTrainedMin{} to \factThDecPenRatioTrainedMax{} as trained, and in \factThDecPriceAboveOneN{} of \factThNPairs{} pairs its higher loss before rounding exceeds the penalty it removes.
\end{itemize}

As trained, the routes tie at 5 to 20 tokens per parameter and the format-trained model leads at 60 (Section~\ref{sec:astrained}). \textbf{A comparison of the two routes therefore measures each model's balance and placement as well as its predictions.} A 16-bit model can be given balance after training without changing its predictions, and a format-trained model loses part of its placement when its stored scales change by as little as 5\%.

%% file: setup.tex
\section{Setup}
\label{sec:setup}\label{sec:routes}

\paragraph{Models and data.}
We train decoder-only language models with the Qwen2 architecture~\citep{yang2024qwen2} and the GPT-2 tokenizer~\citep{radford2019gpt2} from scratch on FineWeb-Edu~\citep{penedo2024fineweb}, at 48M, 114M and 322M parameters, the tied embedding included, for 20, 9 and 5 tokens per parameter; at 48M we also train for 60 tokens per parameter. Training uses AdamW~\citep{loshchilov2019adamw}, a cosine schedule to 10\% of the peak learning rate and batches of 524{,}288 tokens; no token is seen twice. Each size is trained at the peak rate that gave the lowest 16-bit loss among those we tried, $4\times10^{-3}$, $2.4\times10^{-3}$ and $2.4\times10^{-3}$, and the runs at 60 tokens per parameter also at $2\times10^{-3}$. Losses are validation losses in nats per token, on held-out tokens that are the same for every model of a comparison. Appendix~\ref{app:setup} gives the shapes and the remaining settings.

\paragraph{The format.}
NVFP4 stores each element in 4 bits (a sign, 2 exponent bits and 1 mantissa bit, with magnitudes 0, 0.5, 1, 1.5, 2, 3, 4 and 6), with an 8-bit floating-point scale shared by each block of 16 elements and one single-precision scale per tensor~\citep{nvidia2025pretraining}. We round both operands of every linear layer's forward product, the weights and the inputs, to nearest, the output layer included, with blocks along the summation index. Attention products, the embedding lookup and normalization layers are not rounded, no calibration or rotation is applied, and the rounding is simulated in software. A block $z$ is rounded as $Q(z)=s\,\rho(s^{-1}z)$, where the scale $s$ is one sixth of the block's largest magnitude, rounded to an 8-bit floating-point number in units of the tensor's scale, and $\rho$ maps each number to the nearest element magnitude.

\paragraph{Two routes.}
\emph{Rounding afterwards} trains the model in bfloat16 and applies the rounding at inference; we call the result the 16-bit model. \emph{Training under the format} trains with the rounding in every forward pass and serves with the same rounding; we call the result the format-trained model. Its backward products are computed in bfloat16 from the rounded operands and the gradient passes straight through $\rho$. The \emph{scale-gradient rule}, our default (prior forms: Appendix~\ref{app:related}), also passes the gradient of each block's scale: to the gradient $g$ of a block it adds $\operatorname{sign}(z_{i^*})\,|z_{i^*}|^{-1}\langle g,\,Q(z)-z\rangle$ at the element $i^*$ that sets the scale. The \emph{constant-scale rule} omits that term. A \emph{pair} is one model of each route with the same architecture, seed, data order and peak learning rate. In all but \factWsMatchedPairsN{} of the eight pairs at 5 to 20 tokens per parameter the two runs also differ in GPU model, micro-batch or PyTorch build (Appendix~\ref{app:setup}). In Section~\ref{sec:dose} a share $w$ of the micro-batches of every optimizer step, evenly spaced, runs with the rounded forward pass and the rest in 16 bits.

\paragraph{Quantities.}
For a model, the \emph{unrounded loss} is its validation loss without rounding and the \emph{served loss} its validation loss with the rounding; the \emph{penalty} is the served loss minus the unrounded loss. For a pair, the \emph{served difference} is
\begin{equation}
\label{eq:identity}
D \;=\; S(B)-S(A),
\end{equation}
the served loss $S$ of the format-trained model $B$ minus that of the 16-bit model $A$; $D<0$ favors training under the format.

\paragraph{Function and parameterization.}
A model's \emph{function} is the map from a token sequence to next-token probabilities that its stored parameters compute without rounding; we also call its output the model's unrounded predictions. Many settings of the parameters compute one function, and we call each a \emph{parameterization} of it. The unrounded loss depends only on the function. The served loss depends on the parameterization, because the rounding acts on the stored numbers.

%% file: theory.tex
\section{The Served Difference at a Common Parameterization}
\label{sec:decomp}

\paragraph{Rescalings that leave the function unchanged.}
Let a linear map read a hidden vector $x$ through weights $W$, and let $a$ be a vector of positive factors, one per coordinate of $x$. If the layer that writes $x$ multiplies coordinate $j$ by $a_j$ and column $j$ of $W$ is divided by $a_j$, the product $Wx$ is unchanged. The architecture allows this at five places: the gain of each normalization layer against the columns of the maps that read its output (the query, key and value maps; the gate and up maps of the MLP; the output layer), the rows of the value map against the columns of the attention-output map, and the rows of the MLP's up map against the columns of its down map (Appendix~\ref{app:derivations}). Every choice of $a$ at every place gives a parameterization of the same function.

\paragraph{One rule for both models.}
We choose the factors by one rule at every place,
\begin{equation}
\label{eq:rule}
a_j \;\propto\; \biggl(\frac{\|W_{\cdot j}\|_2^2}{\mathbb{E}\,x_j^2}\biggr)^{1/4},
\end{equation}
with geometric mean one and the expectation taken over \factThCalWindows{} validation windows that no evaluation uses. After the rescaling the mean square of each coordinate equals the squared norm of the column that reads it, up to one constant per map; we call such a parameterization \emph{balanced}. A block format rounds an element with an error that grows with the largest element of its block, so a coordinate with a large input and a small column spends its block's range on the input side and one with a small input and a large column spends it on the weight side. From any rescaling of the trained parameters at the five places, within the clip of Appendix~\ref{app:derivations}, the rule reaches the same balanced parameterization up to one constant per tensor, which leaves the served loss unchanged up to floating-point rounding; the net therefore does not depend on how training split the scales at those places. The rule is not ours: the alignment-optimal transform of \citet{federici2026dissecting} reduces to it for diagonal covariances, and OSFP4 optimizes such diagonals for NVFP4 directly~\citep{bendavid2026osfp4}. We use it to intervene on trained models, not as a method.

\paragraph{Three parts.}
Write $A'$ and $B'$ for the 16-bit and the format-trained model after the rescaling. The served difference of Equation~\eqref{eq:identity} is
\begin{equation}
\label{eq:decomp}
\begin{aligned}
D \;=\; &-\underbrace{\bigl[S(A)-S(A')\bigr]}_{\text{balance}} \;-\; \underbrace{\bigl[S(B')-S(B)\bigr]}_{\text{placement}}\\
&+\underbrace{\bigl[S(B')-S(A')\bigr]}_{\text{net}}.
\end{aligned}
\end{equation}
\emph{Balance} is what the rescaling gives the 16-bit model and \emph{placement} is what it takes from the format-trained model. Each compares two parameterizations of one function, so neither is a property of a function. The \emph{net} compares the two functions at parameterizations chosen by the same rule. Since the rescaling leaves the unrounded loss $L$ unchanged, the net is
\begin{equation}
\label{eq:net}
S(B')-S(A') \;=\; \underbrace{\bigl[L(B)-L(A)\bigr]}_{\text{cost}} \;-\; \underbrace{\bigl[P(A')-P(B')\bigr]}_{\text{gain}},
\end{equation}
where $P$ is the penalty: the cost is what the format-trained function pays before rounding, and the gain is the penalty it removes. The net is defined by the rule and not by the best parameterization of each function, which we cannot compute; Section~\ref{sec:net} varies the rule.

\paragraph{Expansion of the penalty.}
Let $h$ be the input of the output layer at one position, $w_v$ the row of the output layer for token $v$, and $p$ the prediction. Rounding the layers before the output layer moves $h$ to $h+\delta$ and the log-probabilities by $\Delta$. We call the variance of $\Delta$ under the model's own prediction the \emph{spread}; half of it is
\begin{equation}
\label{eq:second}
\tfrac12\,\mathbb{E}\,\mathrm{Var}_p(\Delta) \;=\; \tfrac12\,\mathbb{E}\,\delta^{\top}C\,\delta \;=\; \tfrac12\;V\;r\;\phi ,
\end{equation}
with $C=\mathrm{Cov}_{v\sim p}(w_v)$, $V=\mathbb{E}\,h^{\top}Ch$, and
\[
r=\frac{\mathbb{E}\|\delta\|^2}{\mathbb{E}\|h\|^2},\qquad
\phi=\frac{\mathbb{E}\,\delta^{\top}C\,\delta}{\mathbb{E}\|\delta\|^2}\cdot\frac{\mathbb{E}\|h\|^2}{\mathbb{E}\,h^{\top}Ch}.
\]
$V$ is the spread of the model's own log-probabilities, a property of the function. The \emph{arriving error} $r$ is the relative size of the rounding error at the output layer's input. The \emph{response} $\phi$ is how far the predictions move per unit of arriving error, relative to how much they depend on $h$ itself. The first equality holds because $\Delta$ equals the change of the logits up to a constant, and the second is the definition of $\phi$ (Appendix~\ref{app:derivations}). To second order, half the spread is the Kullback--Leibler divergence from the unrounded to the rounded prediction.

The loss on data adds a first-order term. With $y$ the observed token,
\begin{equation}
\label{eq:first}
\begin{aligned}
P \;=\; &-\mathbb{E}\,\Delta_y \;=\; \tfrac12\,\mathbb{E}\,\mathrm{Var}_p(\Delta)\\
&+\, \mathbb{E}\sum_v\bigl(p_v-\mathbf{1}[v=y]\bigr)\Delta_v \;+\; O(\Delta^3).
\end{aligned}
\end{equation}
The second term is the gradient of the unrounded loss with respect to the logits, applied to the change that rounding makes (Appendix~\ref{app:derivations}). It averages to zero when the rounding error is unrelated to that gradient, and the penalty is then half the spread that the rounding causes in the log-probabilities. It is negative when the stored numbers sit where rounding them moves the predictions toward the data. \citet{alizadeh2020gradient} penalize, in training without rounding, the $\ell_1$ norm of the loss gradient with respect to the weights, which bounds the first-order term of rounding, noting that the term ``is not insignificant''. In 4-bit integer quantization-aware training of a pretrained 0.5B model's weights, \citet{xu2026shadow} report a final loss of 3.23 rounded against 3.47 unrounded, so there rounding lowers the loss, which to second order needs a negative first-order term larger in size than half the spread; we measure the two in NVFP4. We call the penalty divided by $\tfrac12\mathbb{E}\,\mathrm{Var}_p(\Delta)$ the \emph{placement ratio}: one for an error unrelated to the gradient, below one for favorable placement.

By Equations~\eqref{eq:second} and~\eqref{eq:first}, balance and placement should come from different terms. A rescaling cannot change $V$. It can change the arriving error, so balance should appear there. It also changes each block's scale and so where each element falls on the grid, which should remove much of a negative first-order term; placement should appear there. Section~\ref{sec:parts} measures both.

%% file: results.tex
\section{Results}
\label{sec:results}

\subsection{As Trained: A Tie at the Shorter Training Lengths, a Lead at the Longest}
\label{sec:astrained}

At 5 to 20 tokens per parameter we trained three seeds at 48M and 114M and two at 322M. On 4 million validation tokens, training under the format serves the lower loss in \factWsNBAhead{} of the \factWsPoolN{} pairs and rounding afterwards in \factWsNAAhead. The differences run from \factWsDMin{} to \factWsDMax{} nats, with mean \factWsPoolMean{} ($p=\factWsPoolP$, two-sided $t$ over the pairs; 95\% interval \factWsPoolCiLo{} to \factWsPoolCiHi). The format-trained model's penalty is \factWsPenShareMin\% to \factWsPenShareMax\% of the 16-bit model's, and its unrounded loss is higher by \factWsCleanGapMin{} to \factWsCleanGapMax{} nats. With the constant-scale rule rounding afterwards is ahead in each of \factWsChainN{} pairs, by \factWsChainMean{} nats on average ($p=\factWsChainP$; 95\% interval \factWsChainCiLo{} to \factWsChainCiHi). At 60 tokens per parameter, on one seed at 48M, training under the format is ahead by \factThEvLongDMag{} nats at $4\times10^{-3}$, the better rate for both routes, and by \factThEvLongDTwoMag{} at $2\times10^{-3}$. With GPTQ~\citep{frantar2023gptq} on the 16-bit model's weights, rounding afterwards is ahead by \factWsGqMean{} nats on average at 20 tokens per parameter or fewer ($p=\factWsGqP$) and behind by \factThGqLongDMag{} at 60. Table~\ref{tab:decomp} (Appendix~\ref{app:decomp}) gives each pair's served difference and Appendix~\ref{app:routes} the tests.

\subsection{After One Rescaling of Both Models, the Format-Trained Model Serves the Higher Loss in \factThDecNetPositiveN{} of \factThNPairs{} Pairs}
\label{sec:net}

\begin{figure}[t]
\centering
\includegraphics[width=\columnwidth]{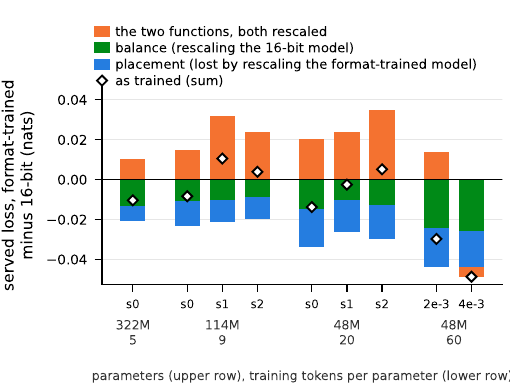}
\caption{The served difference of each pair, split by Equation~\eqref{eq:decomp}. Diamond: served loss of the format-trained model minus that of the 16-bit model, both as trained. Green: balance, the fall of the 16-bit model's served loss under a rescaling that leaves its predictions unchanged. Blue: placement, the rise of the format-trained model's served loss under the same rescaling. Both push the diamond down. Orange: the difference that remains when both models are rescaled; above zero, the format-trained model serves the higher loss. Columns are seeds (s0 to s2) or, at 60 tokens per parameter, peak learning rates; the rows below give each group's parameter count and training tokens per parameter.}
\label{fig:decomp}
\end{figure}

We apply the rescaling of Section~\ref{sec:decomp} to all but one of the eight pairs above (322M seed 1 is left out because its 16-bit model came from an earlier version of the training code) and to the two pairs at 60 tokens per parameter, and evaluate on \factThProbeWindows{} validation windows (Figure~\ref{fig:decomp}; Appendix~\ref{app:decomp} tabulates every term). Every difference in this subsection is taken on these windows, the first \factThProbeWindows{} of the windows of Section~\ref{sec:astrained}; a pair's served difference on them and on all 4 million tokens differs by up to \factThEvalDGapMax{} nats. The unrounded loss of each of the \factThAllModelsN{} models moves by at most \factThDecUnroundedMoveMax{} nats.

\textbf{The rescaling helps every 16-bit model and hurts every format-trained model.} Balance is \factThDecBalanceMin{} to \factThDecBalanceMax{} nats, \factThDecBalanceShareMin\% to \factThDecBalanceShareMax\% of the 16-bit model's penalty (mean \factThDecBalanceTMean, 95\% interval \factThDecBalanceTCiLo{} to \factThDecBalanceTCiHi{} over the \factThNPairs{} pairs). Placement is \factThDecPlacementMin{} to \factThDecPlacementMax{} nats (mean \factThDecPlacementTMean, interval \factThDecPlacementTCiLo{} to \factThDecPlacementTCiHi): the rescaling multiplies the format-trained model's penalty by \factThDecPlacementShareMin{} to \factThDecPlacementShareMax.

\textbf{With both models rescaled, the format-trained model serves the higher loss in \factThDecNetPositiveN{} of \factThNPairs{} pairs.} In all \factThNShort{} pairs at 20 tokens per parameter or fewer the net is positive, \factThDecNetShortMin{} to \factThDecNetShortMax{} nats (mean \factThDecNetShortTMean, 95\% interval \factThDecNetShortTCiLo{} to \factThDecNetShortTCiHi, one-sided $p=\factThDecNetShortTP$). At 60 tokens per parameter it is \factThExLongTwoNet{} at $2\times10^{-3}$ and \factThExLongNet{} at $4\times10^{-3}$. The format-trained model leads as trained in \factThLeadN{} of the \factThNPairs{} pairs on these windows (\factThLeadFourN{} on the 4 million tokens); in \factThLeadOverN{} of them balance and placement together exceed the lead, and in the sixth, the longest training at the better rate, they are \factThLeadLongSharePct\% of it. Over three seeds the net has a standard deviation of \factThNetSeedSdFortyEight{} nats at 48M and \factThNetSeedSdOneFourteen{} at 114M, so the single seed at 60 tokens per parameter does not fix its sign there. At $4\times10^{-3}$ the rescaled format-trained model also keeps a first-order term (\factThExLongFoResidual{} nats) larger in size than the net, so that net does not compare the functions (Section~\ref{sec:limits}).

\textbf{The format-trained function tolerates rounding better, but \factThTolParamSharePctMin\% to \factThTolParamSharePctMax\% of the tolerance seen as trained belongs to the parameterization.} On these windows the format-trained model's penalty is \factThDecPenRatioTrainedMin{} to \factThDecPenRatioTrainedMax{} of the 16-bit model's as trained and \factThDecPenRatioCommonMin{} to \factThDecPenRatioCommonMax{} with both rescaled (\factThTolSecondMin{} to \factThTolSecondMax{} in the second-order term alone, which excludes the placement left after the rescaling). By Equation~\eqref{eq:net} the tolerance that remains is bought with unrounded loss. We call the unrounded loss the format-trained function adds per nat of penalty it removes the \emph{price}; it is \factThDecPriceShortMin{} to \factThDecPriceShortMax{} at 20 tokens per parameter or fewer, and at 60 tokens per parameter \factThDecPriceLongMax{} at $2\times10^{-3}$ and \factThDecPriceLongMin{} at $4\times10^{-3}$, lowered there by the first-order term the rescaled model keeps. The price exceeds one in the \factThDecPriceAboveOneN{} pairs whose net is positive.

\textbf{The split held on pairs added after the first five.} We first split the five pairs of seed 0. Before splitting the pairs of seeds 1 and 2 and those of the constant-scale rule, whose served differences we already knew, we wrote down that balance and placement would be positive at each and the net at least 0.010 nats in the constant-scale pairs. Both held (net \factThCsNetMin{} to \factThCsNetMax{} nats over \factThCsN{} pairs; placement \factThCsPlacementMin{} to \factThCsPlacementMax).

\textbf{After further training of both models without rounding, the net stays positive in every short pair.} The net includes the format-trained model's unrounded loss, and weights trained to be rounded need not sit at the minimum of the unrounded loss. We trained both models of each pair for \factThRxStepPct\% more of their steps without rounding, at the final learning rate, and split the served difference again. The format-trained model's unrounded loss falls by \factThRxExcessMin{} to \factThRxExcessMax{} nats more than the 16-bit model's, its placement ratio for weight rounding rises from at most \factThRxRhoBBeforeMax{} to at least \factThRxRhoBAfterMin, and its served loss rises by \factThRxServedRiseBMin{} to \factThRxServedRiseBMax{} nats, while the 16-bit model's moves by at most \factThRxServedMoveAMag. The net is \factThRxNetShortMin{} to \factThRxNetShortMax{} nats in the \factThNShort{} short pairs, with a price of \factThRxPriceShortMin{} to \factThRxPriceShortMax, and \factThRxLongTwoNet{} and \factThRxLongNet{} at 60 tokens per parameter ($2$ and $4\times10^{-3}$). At a quarter of that rate for \factThRxQStepMult{} times the steps, on the \factThRxQPairN{} pairs with the smallest positive nets, the net is \factThRxQNetShortMin{} to \factThRxQNetShortMax{} nats in the \factThRxQShortN{} short ones. At the final rate, the further training removes the format-trained model's lead in \factThRxLeadLostN{} of the \factThRxLeadN{} short pairs in which it led, and at a quarter of that rate in \factThRxQLeadLostN{} of \factThRxQLeadN.

\textbf{The count holds without rescaling the output layer.} Rescaling the output layer stores it apart from the tied input embedding; leaving it as trained, the net is positive in the same \factThBodyNetPositiveN{} pairs (Appendix~\ref{app:decomp}).

\textbf{Rescaling only the 16-bit model brings it close at the shorter lengths, not at the longest.} In the \factThNShort{} pairs at 20 tokens per parameter or fewer the format-trained model as trained serves \factThDecAfterBalanceShortMagMin{} to \factThDecAfterBalanceShortMagMax{} nats above the rescaled 16-bit model; in \factThShortMarginBelowReproN{} of them that margin is below \factThRescaleReproMax{} nats, the largest change that factors from other windows make to a rescaled model's served loss (Appendix~\ref{app:decomp}). At 60 tokens per parameter it stays ahead of the rescaled 16-bit model, by \factThDecAfterBalanceLongMagMin{} nats at $2\times10^{-3}$ and \factThDecAfterBalanceLongMagMax{} at $4\times10^{-3}$.

\subsection{Balance Lowers the Arriving Error, and Placement Is a First-Order Term}
\label{sec:parts}

\begin{figure*}[t]
\centering
\includegraphics[width=\textwidth]{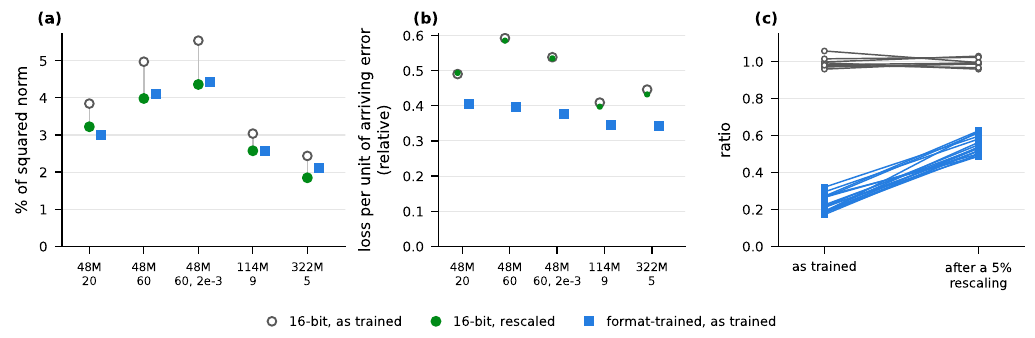}
\caption{Where balance and placement come from. (a) Rounding error at the output layer's input when the layers before it are rounded, as a share of the input's squared norm. Rescaling those layers of a 16-bit model (open to filled circle) brings its error to \factThMechRRescaledOverPartnerMin{} to \factThMechRRescaledOverPartnerMax{} times that of the format-trained partner (square). (b) The output layer's response $\phi$ to that error (Equation~\ref{eq:second}). The same rescaling moves it by at most \factThMechKappaMovePctMax\%; the format-trained model's is lower. Labels give the size and the tokens per parameter; the third pair was trained at half the peak rate of the second. (c) Loss that rounding the weights adds, divided by half the spread it causes in the log-probabilities, for \factThJitNSixteen{} models trained in 16 bits (gray) and \factThJitNB{} format-trained models (blue), as trained and after random factors of about 5\% that leave the function unchanged. A value of one means the rounding error is unrelated to the loss gradient.}
\label{fig:parts}
\end{figure*}

\textbf{Balance.} On the five pairs of seed 0 we round only the layers before the output layer, rescale only those layers (which leaves out the \factThHeadBalanceSharePctMin\% to \factThHeadBalanceSharePctMax\% of balance that rescaling the output layer's input adds), and measure the terms of Equation~\eqref{eq:second} on \factThMechTokens{} tokens (Figure~\ref{fig:parts}a, b). Rescaling a 16-bit model lowers its arriving error $r$ by \factThMechRFallPctMin\% to \factThMechRFallPctMax\% and moves its response $\phi$ by at most \factThMechKappaMovePctMax\%. The format-trained model's arriving error is \factThMechRPartnerFallPctMin\% to \factThMechRPartnerFallPctMax\% below the 16-bit model's as trained, and the rescaled 16-bit model's is \factThMechRRescaledOverPartnerMin{} to \factThMechRRescaledOverPartnerMax{} times the format-trained model's. Training under the format therefore reaches about the arriving error that a rescaling gives a 16-bit model after training. The same rescaling lowers the format-trained model's arriving error by only \factThMechRFallPartnerPctMin\% to \factThMechRFallPartnerPctMax\%.

\textbf{The format-trained model keeps a lower response.} Its response is \factThMechPhiFallPctMin\% to \factThMechPhiFallPctMax\% below the 16-bit model's, and rescaling the layers before the output layer, which leaves $h$ and $C$ unchanged and changes only the error, leaves that gap open. Rescaling the output layer's input changes $r$ and $\phi$ but not their product (Appendix~\ref{app:derivations}); we did not measure $\phi$ after it. The product $r\phi$, the spread that rounding the layers before the output layer causes relative to $V$, is \factThMechRhoPartnerOverTrainedMin{} to \factThMechRhoPartnerOverTrainedMax{} of the 16-bit model's in the format-trained model as trained and \factThMechRhoPartnerOverRescaledMin{} to \factThMechRhoPartnerOverRescaledMax{} of the rescaled 16-bit model's.

\textbf{Placement.} We round only the weights and compare the loss this adds with half the spread it causes in the log-probabilities (Figure~\ref{fig:parts}c). For the \factThJitNSixteen{} models trained in 16 bits the ratio is \factThJitShareSixteenMin{} to \factThJitShareSixteenMax, so the first-order term of Equation~\eqref{eq:first} is small next to the second-order one. For \factThJitNB{} format-trained models, of three sizes and four backward rules (Appendix~\ref{app:routes}), it is \factThJitShareBMin{} to \factThJitShareBMax: a negative first-order term offsets the second-order one down to that fraction. We then multiply the rows of each up map and value map by random factors $e^{0.05\xi}$, with $\xi$ standard normal, divide the columns of the maps that read them, and do the same at the output layer's input. The unrounded loss moves by at most \factThJitUnroundedMove{} nats. The ratio of the format-trained models rises to \factThJitShareBFiveMin{} to \factThJitShareBFiveMax{}, and their weight-rounding penalty grows \factThJitWRiseBMin{} to \factThJitWRiseBMax{} times, against \factThJitWRiseSixteenMin{} to \factThJitWRiseSixteenMax{} for the 16-bit models. The half-spread that rounding their weights causes is \factThJitHalfVarFiveMin{} to \factThJitHalfVarFiveMax{} times its value before the rescaling: the rounding moves the predictions about as far as before, and less of that move is toward the data.

\textbf{A 5\% rescaling raises the served difference in every pair.} With both operands rounded, the random factors raise the penalty of the format-trained models \factThJitBothRiseBMin{} to \factThJitBothRiseBMax{} times and multiply that of the 16-bit models by \factThJitBothRiseSixteenMin{} to \factThJitBothRiseSixteenMax. They give a 16-bit model no balance, yet the served difference rises in each of the \factThNShort{} pairs at 20 tokens per parameter or fewer, by \factThJitDFiveShiftMin{} to \factThJitDFiveShiftMax{} nats (mean \factThJitShiftTMean, 95\% interval \factThJitShiftTCiLo{} to \factThJitShiftTCiHi), while the 16-bit models' own served loss moves by \factThJitSixteenMoveMin{} to \factThJitSixteenMoveMax. In \factThJitDFiveFlipN{} of those pairs rounding afterwards moves ahead. At 60 tokens per parameter the difference rises from \factThJitLongDZero{} to \factThJitLongDFive{} nats, and the format-trained model stays ahead.

\textbf{GPTQ moves the two models in opposite directions.} GPTQ, which chooses each layer's rounded weights to reproduce that layer's unrounded output, lowers the 16-bit model's served loss in each of the eight pairs of Section~\ref{sec:astrained} at 20 tokens per parameter or fewer, by \factWsGqGainAMin{} to \factWsGqGainAMax{} nats (\factThGqLongGainA{} at 60), and raises the format-trained model's, by \factWsGqLossBMin{} to \factWsGqLossBMax{} (\factThGqLongLossB{} at 60): the points it chooses serve a 16-bit model better than the nearest ones and a format-trained model worse than the ones it was trained on.

\subsection{A Smaller Share of Rounded Passes Buys Tolerance at a Lower Price}
\label{sec:dose}

\begin{figure}[t]
\centering
\includegraphics[width=\columnwidth]{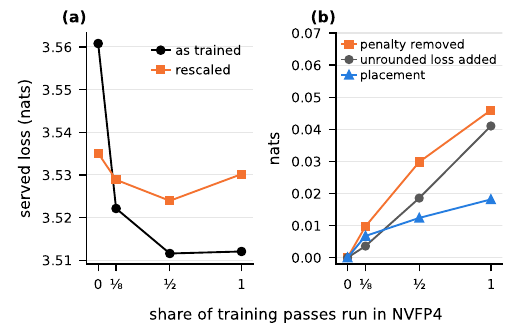}
\caption{Rounding a share of the training passes (48M, 60 tokens per parameter, one seed per share). (a) Served loss on \factThProbeWindows{} validation windows, as trained and after the rescaling of Section~\ref{sec:decomp}. (b) Relative to the 16-bit model, with both models rescaled: the penalty that the share removes and the unrounded loss it adds (Equation~\ref{eq:net}); and the placement that the rescaling takes away.}
\label{fig:dose}
\end{figure}

If tolerance is bought with unrounded loss, a smaller share of rounded passes should buy less of both, and the best share is where the next nat of penalty removed costs more than a nat of unrounded loss. At 48M and 60 tokens per parameter we rounded the forward pass on a share of one eighth, one half or all of the micro-batches (Figure~\ref{fig:dose}; one seed per share). On 4 million tokens the served losses at shares of zero, one eighth, one half and one are \factThEvZeroServed, \factThEvEighthServed, \factThEvHalfServed{} and \factThEvFullServed: a share of one eighth removes \factThEvEighthRemovedPct\% of the penalty that rounding every pass removes for \factThEvEighthCostPct\% of its cost in unrounded loss, and one half removes \factThEvHalfRemovedPct\% for \factThEvHalfCostPct\%. With both models rescaled, the price is \factThDoseEighthPrice, \factThDoseHalfPrice{} and \factThDoseFullPrice{} at the three shares, and from one half to all passes each further nat of penalty removed costs \factThDoseMarginalHalfFull{} nats of unrounded loss (\factThEvMarginalHalfFull{} as trained, on 4 million tokens). At the full share the rescaled model keeps a first-order term larger in size than the net (Section~\ref{sec:net}), which lowers its penalty and so its price and the step from one half; at one eighth and one half the term is smaller (\factThDoseEighthFo{} and \factThDoseHalfFo{} nats).

The served losses at one half and at one differ by less than the spread of the format-trained route over three seeds at 48M and 20 tokens per parameter (\factWsFortyEightMSpreadB{} nats), so these runs do not locate the best share. At this training length the net is negative at all three shares (\factThDoseEighthNet, \factThDoseHalfNet{} and \factThDoseFullNet{} nats), each within twice the net's standard deviation over seeds at 48M and 20 tokens per parameter (\factThNetSeedSdFortyEight) of zero.

%% file: related.tex
\section{Related Work}
\label{sec:related}

\paragraph{Comparisons of the two routes.}
Loss laws with a post-training degradation term~\citep{kumar2024scaling} or for 4-bit quantization-aware training~\citep{chen2025scaling} do not show the two routes on matched models. Direct comparisons (Section~\ref{sec:intro}, Appendix~\ref{app:related}) report the two models' losses or accuracies; none applies one function-preserving transform to both models. In quantization-aware training of a pretrained 0.5B model with 4-bit integer weights, \citet{xu2026shadow} find the rounded loss falling while the unrounded loss rises, as it does between our routes.

\paragraph{Function-preserving transforms.}
\citet{bendavid2026osfp4} optimize one diagonal per linear map for the NVFP4 error of the product and state that for formats with enough exponent bits ``SmoothQuant-style diagonal scaling is quite useless'', and that ``The picture is different for the FP4 E2M1 format''; on pretrained Llama models, SmoothQuant's diagonal lowers the NVFP4 perplexity of rounding to nearest~\citep{salmani2026dualquant}. In a study of FP4 quantization, \citet{whalen2026kbbq} conclude that ``diagonal rescaling leaves $\kappa$ unchanged''; under NVFP4's block scales we measure that a diagonal rescaling removes \factThDecBalanceShareMin\% to \factThDecBalanceShareMax\% of a 16-bit model's penalty. These works transform a trained 16-bit model; we apply one such transform to the models of both routes to split their difference. That training selects a point among the parameterizations of a function is known for weight decay, whose minimizer over the rescalings \citet{stock2019equinormalization} compute, and for gradient noise~\citep{ziyin2025noisebalance}; \citet{terin2026scale} adds a penalty that ``selects a representative within each orbit'', and GaugeQuant adds a loss term to 16-bit training that ``breaks the symmetries, thus selecting a basis that minimizes activation outliers'' for later quantization~\citep{bento2026gaugequant}. These works describe or choose the point that training without rounding reaches; we measure the point that training under the format reaches.

\paragraph{Models trained to a grid.}
For integer convolutional networks, \citet{shkolnik2020robust} find that a change of 2\% in the quantization step sharply lowers the accuracy of a model trained under the quantizer, and \citet{park2022symmetry} repeat the test. In language models trained under a quantizer with a fitted block transform, replacing the transform late in training raises the loss ``although it would lower the layer error'', which TWIST attributes to the network having ``adapted to the specific quantized function it is trained with''~\citep{anonymous2026twist}. Concurrently with this work, \citet{stamate2026checkpoint} split the divergence of an exported quantization-aware checkpoint of a pretrained model from the original into the checkpoint's drift, its own rounding error and a signed interaction, and find that preparing the checkpoint ``alters the behavior of the uncompressed model itself, and only the target format cancels this shift''. For NVFP4 training of language models, \citet{chen2026tetrajetv2} report ``a growing number of latent weights lying close to the quantization decision threshold'' and treat it as a defect. \citet{liu2023oscillationfree} write that under weight oscillation ``the final model is just a random snapshot of the model in oscillation'', and \citet{wenshoj2025oscillations} that ``training with oscillations followed by post-training quantization (PTQ) is sufficient to recover the performance of QAT in most cases''. A second-order account of quantization-aware training assumes ``that the first-order term is negligible near an optimum''~\citep{counathe2026quasar}. Our placement ratio measures that term against the second-order one, for language models in NVFP4 (Section~\ref{sec:parts}).

\paragraph{A share of rounded passes.}
Quant-Noise quantizes a random subset of the weights in each forward pass and reports ``the potential benefit of partial quantization during training''~\citep{fan2021quantnoise}, and \citet{dremov2026compute} find that the loss-optimal share of quantization-aware training after full-precision training grows with compute. That a partial share can match the full one is therefore known. Section~\ref{sec:dose} adds the price of each share, the unrounded loss it adds per nat of penalty it removes; on one seed per share, the price falls as the share falls.

%% file: limits.tex
\section{Limitations}
\label{sec:limits}

\paragraph{The net is relative to a rule.}
Balance and placement need no rule to be meaningful; the net, which compares two functions, does. Under SmoothQuant's rule with migration strength one half~\citep{xiao2023smoothquant}, balance and placement are positive in all \factThNPairs{} pairs, and the net is positive in all \factThNShort{} short pairs before and after the further training of Section~\ref{sec:net} (smallest \factThMaxRxNetShortMin{} nats, below the calibration bound that follows). Another rule could give another net, and we do not know the best parameterization of either function. Factors computed from other windows move the net by at most \factThCalNetMoveMax{} nats in the \factThCalNetPairsN{} pairs tested (Appendix~\ref{app:decomp}).

\paragraph{Training length and peak rate.}
At 48M, 20 tokens per parameter and seed 0 the net is \factThRateNetLow{} at $2\times10^{-3}$ and \factThRateNetHigh{} at $8\times10^{-3}$ (below the calibration bound), half and double the rate of $4\times10^{-3}$ at which each route serves its lowest loss of the three. The pairs at 60 tokens per parameter and the runs with a share of rounded passes have one seed each, and we do not know the sign of the net for longer training. The loss that post-training rounding adds has been found to grow with the number of training tokens~\citep{kumar2024scaling}.

\paragraph{Block format.}
Under MXFP4, whose block scales are powers of two, the rescaling changes at most \factThMxScaleChangedPct\% of the MXFP4-trained model's block scales (\factThNvScaleChangedPctMin\% to \factThNvScaleChangedPctMax\% under NVFP4) and leaves more of its first-order term than the size of the net, so the net does not compare functions there. With NVFP4's scale arithmetic (E4M3 block scales and an FP32 tensor scale) on MXFP4's blocks of 32, in one pair at 48M, the rescaling changes \factThSScaleChangedPct\% of the block scales and leaves a first-order term smaller in size than the net (\factThSFoResidual{} against \factThSNet{} nats), as in \factThFoBelowNetN{} of the \factThNPairs{} NVFP4 pairs (Appendix~\ref{app:decomp}). MXFP4 is therefore outside the claim through its scale arithmetic, not its block size. Our claim is for NVFP4's scale arithmetic, on blocks of 16 (\factThNPairs{} pairs) and 32 (one pair).

\paragraph{Scope of the runs.}
The models have 48M to 322M parameters, one architecture family, one corpus and AdamW, and we evaluate validation loss only. Attention products and embeddings are not rounded, and the setup is not the published NVFP4 training recipe~\citep{nvidia2025pretraining}. The measurements of Equation~\eqref{eq:second} use one seed per pair. Why 16-bit training leaves the scales where it does is open.

\paragraph{Matching.}
The runs span three PyTorch builds, several GPU models and micro-batches; in only \factWsMatchedPairsN{} of the eight pairs of Section~\ref{sec:astrained} do both runs share all three (Appendix~\ref{app:setup}). Balance, placement and the placement ratio, each measured within one model, do not depend on the matching; the net and the served difference do.

%% file: conclusion.tex
\section{Conclusion}
\label{sec:conclusion}

Where a model trained under NVFP4 serves a lower loss than a 16-bit model rounded afterwards, most of its lead comes from how the model is stored: its scales are closer to balance for the format, and its weights sit where rounding them costs less loss than the move of its predictions implies. A rescaling that leaves the unrounded predictions unchanged gives the first to a 16-bit model and removes \factThFoRemovedPctMin\% to \factThFoRemovedPctMax\% of the second from the format-trained model; after it the format-trained model serves the higher loss in \factThDecNetPositiveN{} of \factThNPairs{} pairs: the tolerance its function keeps costs more loss before rounding than it removes.

Three implications follow that we have not tested. A format-trained model that is re-parameterized after training, for another block layout or by folding scales, should be expected to lose its placement. A 16-bit model rescaled and then rounded with a calibrated method could serve below the format-trained model also at long training, if the two gains add. And reports that training under a format makes a model robust should be checked after a common rescaling before the robustness is read as a property of the function.

%% file: app-derivations.tex
\section{Rescalings and Derivations}
\label{app:derivations}

\paragraph{The five places.}
Each layer of the model computes $u\mapsto u+\mathrm{Attn}(N_1u)$ and then $u\mapsto u+\mathrm{MLP}(N_2u)$, where $N_k u=\gamma_k\odot\mathrm{rms}(u)^{-1}u$ is a normalization with gain $\gamma_k$, the attention reads $N_1u$ through query, key and value maps and writes through an output map, and $\mathrm{MLP}(x)=W_{\mathrm{down}}\bigl(\sigma(W_{\mathrm{gate}}x)\odot W_{\mathrm{up}}x\bigr)$. The output layer reads the final normalization $N_fu$. For positive vectors $a$, each of the following leaves every layer's output unchanged:
(i) $\gamma_1\to a\odot\gamma_1$ with the columns of the query, key and value maps divided by $a$;
(ii) $\gamma_2\to a\odot\gamma_2$ with the columns of $W_{\mathrm{gate}}$ and $W_{\mathrm{up}}$ divided by $a$;
(iii) the rows of the value map, and its bias, multiplied by $a$ and the columns of the attention-output map divided by $a$, since attention mixes values linearly over positions; query heads that share a value head share its factors;
(iv) the rows of $W_{\mathrm{up}}$ multiplied by $a$ and the columns of $W_{\mathrm{down}}$ divided by $a$, since the MLP is linear in its up branch;
(v) the final gain $\gamma_f\to a\odot\gamma_f$ with the columns of the output layer divided by $a$. The output layer shares its matrix with the input embedding, so (v) stores the two apart; the embedding is not rounded. The variant of Section~\ref{sec:net} that leaves the output layer as trained applies (i) to (iv) only.

\paragraph{The rule.}
For a map with column energies $g_j=\|W_{\cdot j}\|_2^2$ and input energies $m_j=\mathbb{E}\,x_j^2$, the rescaled energies are $g_ja_j^{-2}$ and $m_ja_j^2$. By the Cauchy--Schwarz inequality
\[
\Bigl(\sum_j m_ja_j^2\Bigr)\Bigl(\sum_j g_ja_j^{-2}\Bigr)\;\ge\;\Bigl(\sum_j\sqrt{m_jg_j}\Bigr)^2,
\]
with equality exactly when $m_ja_j^2\propto g_ja_j^{-2}$, that is $a_j^4\propto g_jm_j^{-1}$, which is Equation~\eqref{eq:rule}; then $m_ja_j^2=g_ja_j^{-2}$ up to one constant. Where several maps read one input, as at (i) and (ii), $g_j$ is the sum of their column energies, each divided by the mean squared norm of that map's output. At (iii) the energies are summed over the query heads that share a value head. At (v) the column energy is weighted by the mean prediction, $g_j=\sum_v\bar p_vW_{vj}^2$. Factors are normalized to geometric mean one and clipped to $[10^{-3},10^{3}]$; (iii) and (iv) are applied before (i) and (ii), which use the rescaled value and up maps. The alignment-optimal transform of \citet{federici2026dissecting} (their Eq.~7) is the square root of $\Sigma_w\#\Sigma_x^{-1}$, with $\#$ the matrix geometric mean; for diagonal $\Sigma_w=\mathrm{diag}(g)$ and $\Sigma_x=\mathrm{diag}(m)$ this is the diagonal matrix with entries $(g_jm_j^{-1})^{1/4}$.

\paragraph{Equation~\eqref{eq:second}.}
At one position let $z=Wh$ be the logits and $p=\mathrm{softmax}(z)$. A change $\delta$ of $h$ changes the logits by $W\delta$ and the log-probabilities by $\Delta=W\delta-c\mathbf{1}$ for a scalar $c$, so $\mathrm{Var}_p(\Delta)=\mathrm{Var}_p(W\delta)=\delta^{\top}C\delta$ with $C=\mathrm{Cov}_{v\sim p}(w_v)$, without approximation when the output layer is not rounded. Computed in the bfloat16 arithmetic of the evaluation, the left side is \factThMechCheckMin{} to \factThMechCheckMax{} times the right side on \factThMechCheckN{} models. Since the rounded prediction sums to one, $\mathbb{E}_p e^{\Delta}=1$, and expanding the logarithm gives $\mathbb{E}_p\Delta=-\tfrac12\mathrm{Var}_p(\Delta)+O(\Delta^3)$: the Kullback--Leibler divergence from the unrounded to the rounded prediction is half the variance of $\Delta$. The identity $\mathbb{E}\,\delta^{\top}C\delta=V\,r\,\phi$ is the definition of $r$ and $\phi$. Also $h^{\top}Ch=\mathrm{Var}_p(z)=\mathrm{Var}_p(\log p)$, so $V$ is the mean variance of the model's own log-probabilities.

\paragraph{Equation~\eqref{eq:first}.}
The penalty at one position is $-\Delta_y=-\mathbb{E}_p\Delta+\bigl(\mathbb{E}_p\Delta-\Delta_y\bigr)=\tfrac12\mathrm{Var}_p(\Delta)+\sum_v(p_v-\mathbf{1}[v=y])\Delta_v+O(\Delta^3)$. The gradient of the loss $-\log p_y$ with respect to the logits is $p-e_y$, and $\sum_v(p_v-\mathbf{1}[v=y])\,c=0$, so the middle term is that gradient applied to the change of the logits. Equation~\eqref{eq:first} holds for any perturbation of the model, in particular for rounding the weights only, as in Figure~\ref{fig:parts}c.

\paragraph{Invariance.}
Rescaling (v) maps $h\to a\odot h$, $\delta\to a\odot\delta$ and $C\to\mathrm{diag}(a)^{-1}C\,\mathrm{diag}(a)^{-1}$, so $\delta^{\top}C\delta$ and $V$ are unchanged while $r$ and $\phi$ are not: only their product is independent of the coordinates of the output layer's input. Rescalings (i) to (iv) leave $h$ and $C$ unchanged, so under them a change of $r\phi$ at fixed $\phi$ is a change of the arriving error.

\paragraph{The balanced parameterization does not depend on the starting one.}
At one place, start from $\tilde x=d\odot x$ and $\tilde W=W\,\mathrm{diag}(d)^{-1}$ for any positive $d$, which computes the same function. Equation~\eqref{eq:rule} gives $\tilde a_j\propto a_j/d_j$, and after the normalization to geometric mean one $\tilde a_j\tilde x_j=\bar d\,a_jx_j$ with $\bar d$ the geometric mean of $d$: the two rescalings differ by one constant per place. At (i) and (ii) each map's column energies are divided by its own output energy, so the constant that (iii) and (iv) leave on the value and up maps cancels; the other output energies and the mean prediction at (v) are unchanged by every rescaling at the five places. The whole rescaling therefore agrees up to one constant per tensor, as long as no factor reaches the clip. NVFP4 rounds $W/k$ to the rounding of $W$ divided by $k$ up to floating-point rounding, since the FP32 tensor scale takes the factor and the block and element codes do not change, and likewise the inputs, so these constants leave the served loss unchanged up to floating-point rounding. On both models of the 48M pair at 20 tokens per parameter, $4\times10^{-3}$ and seed 0 we multiplied random factors with log standard deviation \factThInvSigma{} into all five places and then applied the rule: the rescaled weights differ from those reached from the trained parameterization by one factor per tensor (log standard deviation of the ratio at most \factThInvRatioSdMax{} in every tensor), and the served loss by at most \factThInvServedMoveMax{} nats.

%% file: app-setup.tex
\section{Settings of the Runs}
\label{app:setup}

\input{settings-table-w7}

\paragraph{Models and evaluation.}
The Qwen2 architecture uses rotary position encodings, grouped-query attention and tied input and output embeddings; the warmup lasts 200 steps (Table~\ref{tab:settings}). The validation loss is computed on held-out tokens, the same tokens for every model of a comparison: 4 million for the comparison of the routes as trained and for the shares of rounded passes, \factThProbeWindows{} windows (\factThProbeTokens{} predicted tokens) for the split of Section~\ref{sec:net} and for the random rescalings, and \factThMechTokens{} tokens for the measurements of Equation~\eqref{eq:second}. The factors of the rescaling come from \factThCalWindows{} further validation windows.

\paragraph{Scales and micro-batches.}
The single-precision scale of an activation tensor is computed in each forward call from the largest magnitude in the layer's whole input, so one scale is shared by the sequences of a micro-batch. The evaluation micro-batch is 8 for the comparison of the routes as trained (Table~\ref{tab:settings} lists the micro-batches of all our runs) and 2 for the split, the random rescalings and the measurements of Equation~\eqref{eq:second}. The \factThProbeWindows{} windows are the first \factThProbeWindows{} of the windows that make up the 4 million tokens, and a model's served loss differs between the two by up to \factThEvalSGapMax{} nats and a pair's served difference by up to \factThEvalDGapMax{} (Table~\ref{tab:decomp}); every difference we report is taken within one evaluation.

\paragraph{The runs at 60 tokens per parameter.}
The \factThLongRunsN{} runs at 48M and 60 tokens per parameter (a 16-bit and a format-trained model at each of two rates, and the shares of one half and one eighth) take \factThLongSteps{} optimizer steps each and share seed, GPU model, PyTorch build and a micro-batch of \factThLongMicro{} sequences. A run with share $w$ rounds micro-batch $k$ of the run when $\lfloor(k+1)w\rfloor>\lfloor kw\rfloor$, so the rounded micro-batches are evenly spaced within every optimizer step, and the gradients of all micro-batches of a step are accumulated into one update.

\paragraph{Differences within pairs.}
Of the eight pairs at 5 to 20 tokens per parameter, \factWsPairsHwDiffN{} differ in GPU model or training micro-batch: 48M seed 0 and 114M seed 1 (an RTX 5090 at 16 sequences against an RTX 3090 at 8) and 322M seed 0 (4 sequences against 2 for the first 300 steps). The 16-bit model of 322M seed 1 came from an earlier version of the training code and ran 3{,}070 steps against 3{,}051; that pair is left out of the split. The runs record three PyTorch builds (2.11, 2.12 and 2.15); the format-trained runs of 48M seed 2 and 114M seeds 1 and 2 used 2.11, and those \factWsBuildElevenN{} pairs give the three highest served differences at their sizes (mean \factWsBuildElevenMean, against \factWsBuildOtherMean{} for the other five), so the spread over seeds cannot be separated from the build. In only \factWsMatchedPairsN{} of the eight pairs, 48M seed 1 and 114M seed 0, do both runs share build, GPU model and micro-batch.

\paragraph{Rates.}
Before these pairs we trained 16-bit models of seed 0 at seven peak rates from $1.5\times10^{-4}$ to $8\times10^{-3}$ at 48M, seven from $1.5\times10^{-4}$ to $4.8\times10^{-3}$ at 114M and four from $3\times10^{-4}$ to $2.4\times10^{-3}$ at 322M; the rates of Section~\ref{sec:setup} gave the lowest unrounded loss. At 322M the next rate, $4.8\times10^{-3}$, broke down under both routes. Two of the 48M models of that search, at $2$ and $8\times10^{-3}$, were trained on a host later found to have a memory fault; 16-bit models at $2$, $4$ and $8\times10^{-3}$ trained on other hosts are also best at $4\times10^{-3}$, both unrounded (\factWsFortyEightMACleanRateTwo, \factWsFortyEightMACleanRateFour{} and \factWsFortyEightMACleanRateEight) and rounded to NVFP4 (\factWsFortyEightMARateTwo, \factWsFortyEightMARateFour{} and \factWsFortyEightMARateEight). On seed 0 the format-trained route also serves its lowest loss at these rates among half, one and two times each. Every run uses a cosine schedule to 10\% of the peak rate. The published NVFP4 training recipe, which our setup does not follow, keeps part of the model in 16 bits and adds a Hadamard transform, two-dimensional scaling and stochastic rounding in the backward pass~\citep{nvidia2025pretraining}.

%% file: settings-table-w7.tex
\begin{table*}[t]
\caption{Model shapes and training and evaluation settings, read from each run's records and from the code. Parameters count the tied embedding once. A micro-batch of $m$ sequences is one forward call: the gradient of a step is accumulated over the calls that make up its 512 sequences, and the per-tensor scale of the activations is taken over all $m$ sequences of the call. Where runs of one size differ, all values are listed.}
\label{tab:settings}
\small
\begin{tabular*}{\textwidth}{@{}l@{\extracolsep{\fill}}rrr@{}}
\toprule
Size & 48M & 114M & 322M \\
\midrule
Layers & 8 & 12 & 24 \\
Hidden width & 512 & 768 & 1024 \\
Heads (query / key-value) & 8 / 2 & 12 / 4 & 16 / 4 \\
Head dimension & 64 & 64 & 64 \\
MLP width (SwiGLU) & 1408 & 2048 & 2816 \\
Parameters, total & 48.3M & 114.2M & 322.1M \\
Parameters, non-embedding & 22.6M & 75.5M & 270.6M \\
Vocabulary, padded & 50{,}304 & 50{,}304 & 50{,}304 \\
Sequence length & 1024 & 1024 & 1024 \\
Training tokens per parameter & 20 & 9 & 5 \\
Optimizer steps & 1{,}850 & 1{,}907 & 3{,}051--3{,}070 \\
Micro-batch, training & 4/8/16 & 8/16 & 2/4 \\
Micro-batch, evaluation & 4/8 & 4/8 & 4/8 \\
\bottomrule
\end{tabular*}
\par\smallskip\raggedright
\textbf{Tokenizer.} gpt2 (50{,}257 tokens). \newline \textbf{Optimizer.} AdamW, $\beta=(0.9, 0.95)$, $\epsilon=10^{-8}$; weight decay 0.1 on matrices and the tied embedding, none on norms and biases; gradient clipping at global norm 1.0. \newline \textbf{Schedule.} linear warmup over 200 steps, then cosine to 0.1 of the peak; batch 524{,}288 tokens (512 sequences). \newline \textbf{Precision.} float32 master weights and optimizer state; forward and backward under bfloat16 autocast. \newline \textbf{Rounded forward.} both operands of every linear layer, the head included, cast to bfloat16 and rounded to the format; product in bfloat16; bias, attention products, embedding and norms not rounded. \newline \textbf{Scales.} activations: per tensor, dynamic, from the absmax of the layer's whole input in each forward call, so one scale for all sequences of a micro-batch, no calibration; weights: from the weight's absmax; blocks: E4M3, rounded to nearest, saturating at 6 times the block scale. \newline \textbf{Backward of the format-trained runs.} straight through the element rounding, with no mask on saturated elements; the backward products use the rounded operands in bfloat16, $dX=dY\,Q(W)$ and $dW=dY^{\top}Q(X)$; the gradient of each block's absolute-maximum scale is added at the element that sets it (Section~\ref{sec:routes}). \newline \textbf{Evaluation.} the first 3{,}902 windows of 1{,}025 tokens of the held-out file, 3{,}995{,}648 predicted tokens; checkpoint in float32, forward under bfloat16 autocast; final weights.
\end{table*}

%% file: app-decomp.tex
\section{The Split for Every Pair}
\label{app:decomp}

\begin{table}[h]
\caption{The terms of Equations~\eqref{eq:decomp} and~\eqref{eq:net} for every pair, in nats on \factThProbeWindows{} validation windows. $D$: served loss of the format-trained model minus that of the 16-bit model, as trained; the column before it gives the same difference on the 4 million tokens of Section~\ref{sec:astrained}. Balance: fall of the 16-bit model's served loss under the rescaling. Placement: rise of the format-trained model's served loss under it. Net: $D$ with both models rescaled; it equals cost minus gain up to the change of the unrounded loss under the rescaling. Cost: unrounded loss of the format-trained model minus that of the 16-bit model. Gain: penalty of the rescaled 16-bit model minus that of the rescaled format-trained model. Upper block: scale-gradient rule; lower block: the same 16-bit models against format-trained models of the constant-scale rule.}
\label{tab:decomp}
\centering
\small
\input{table-decomp}
\end{table}

Table~\ref{tab:decomp} gives every term behind Figure~\ref{fig:decomp}. Three checks of the measurement follow.

\paragraph{The function is unchanged.}
In exact arithmetic the rescaling leaves every layer's output unchanged (Appendix~\ref{app:derivations}). In the bfloat16 arithmetic of the evaluation the unrounded loss of the \factThAllModelsN{} models of the scale-gradient pairs moves by at most \factThDecUnroundedMoveMax{} nats, and under the random rescalings of Section~\ref{sec:parts} by at most \factThJitUnroundedMove.

\paragraph{The calibration windows.}
The factors of Equation~\eqref{eq:rule} use the input energies of \factThCalWindows{} validation windows that no evaluation uses. For \factThRescaleReproN{} models we also computed the factors from the first \factThCalWindows{} evaluation windows; the served loss of the rescaled model differs by at most \factThRescaleReproMax{} nats between the two, and the net of the \factThCalNetPairsN{} pairs of seed 0 among them by at most \factThCalNetMoveMax; at 60 tokens per parameter and $4\times10^{-3}$ the net moves from \factThExLongNet{} to \factThExLongNetEvalWin{} nats.

\paragraph{Leaving the output layer as trained.}
Rescaling the output layer's columns stores that layer apart from the input embedding; this step contributes \factThHeadBalanceSharePctMin\% to \factThHeadBalanceSharePctMax\% of balance and \factThHeadPlacementSharePctMin\% to \factThHeadPlacementSharePctMax\% of placement. With rescalings (i) to (iv) of Appendix~\ref{app:derivations} only, balance is \factThBodyBalanceMin{} to \factThBodyBalanceMax{} nats and placement \factThBodyPlacementMin{} to \factThBodyPlacementMax, both positive in every pair; the format-trained model's penalty is \factThBodyPenRatioCommonMin{} to \factThBodyPenRatioCommonMax{} of the 16-bit model's with both rescaled; and the net is \factThBodyNetShortMin{} to \factThBodyNetShortMax{} nats at 20 tokens per parameter or fewer and \factThBodyNetLongMax{} and \factThBodyNetLongMin{} at 60 ($2$ and $4\times10^{-3}$); in the second of these, balance and placement are \factThLeadLongShareBodyPct\% of the lead.

\paragraph{Further training without rounding.}
For the check of Section~\ref{sec:net}, both models of each pair continue on the next unseen windows of the pair's data order for \factThRxStepPct\% of the run's steps at the run's batch size, with AdamW as in training and an unrounded forward pass. Fresh optimizer moments are first filled over 10 steps at learning rate zero; the rate then rises linearly over the first 5 of these steps to the run's final rate and stays there. Each model's predictions move from their values before by a Kullback-Leibler divergence of \factThRxKlMin{} to \factThRxKlMax{} nats per token, and the factors are refit before the split is recomputed. The second protocol uses a quarter of the final rate for \factThRxQStepMult{} times the steps.

\paragraph{MXFP4.}
With both operands of every linear layer rounded in MXFP4 (E2M1 elements, one power-of-two scale per 32 elements), the same rescaling and evaluation split the two MXFP4 pairs at 48M, 20 tokens per parameter and seed 0, whose 16-bit models are those of the NVFP4 pairs at the same rate. As trained, the MXFP4-trained model's served loss differs from the 16-bit model's by \factThMxFourLead{} and \factThMxTwoLead{} nats at $4$ and $2\times10^{-3}$, and rounding its weights lowers its loss (placement ratio \factThMxRhoBFour{} and \factThMxRhoBTwo). The rescaling changes \factThMxCodeChangedPctMin\% of its element codes, about as many as for an NVFP4-trained model (\factThNvCodeChangedPctMin\% to \factThNvCodeChangedPctMax\%), but at most \factThMxScaleChangedPct\% of its block scales, against \factThNvScaleChangedPctMin\% to \factThNvScaleChangedPctMax\%. It leaves \factThMxFoResidualFour{} and \factThMxFoResidualTwo{} nats of the MXFP4-trained model's first-order term at $4$ and $2\times10^{-3}$ (\factThFoResidualMax{} to \factThFoResidualMin{} for the NVFP4-trained models), more in size than the net, \factThMxFourNet{} and \factThMxTwoNet. A second step multiplies the factors at the five places by fixed powers $2^{k}$ with $k$ not an integer ($2^{1/2}$ and $2^{1/4}$ in one draw, $2^{1/3}$ and $2^{2/3}$ in the other). It leaves the function unchanged, moves the served loss of the two rescaled NVFP4 models of the 48M pair at $4\times10^{-3}$ by at most \factThShiftNvMove{} nats, and changes \factThShiftScaleChangedPctMin\% to \factThShiftScaleChangedPctMax\% of the MXFP4 block scales. The MXFP4-trained model's first-order term is then \factThShiftResidualMin{} to \factThShiftResidualMax{} nats, and the net is \factThShiftNetFourMin{} and \factThShiftNetFourMax{} at $4\times10^{-3}$ and \factThShiftNetTwoMin{} and \factThShiftNetTwoMax{} at $2\times10^{-3}$. The shift removes more of the first-order term in every case, but leaves \factThShiftResidualMin{} to \factThShiftResidualMax{} nats against \factThFoResidualMin{} to \factThFoResidualMax{} under NVFP4, and the net at $2\times10^{-3}$ stays below zero; MXFP4 stays outside the claim.

\paragraph{E4M3 scales on blocks of 32.}
MXFP4 differs from NVFP4 in its scale arithmetic (a power-of-two scale per block and no tensor scale) and in its block size. To separate the two, we trained one model at 48M, 20 tokens per parameter, $4\times10^{-3}$ and seed 0 with both operands of every linear layer rounded to E2M1 elements under an E4M3 scale per 32 elements and the FP32 tensor scale, NVFP4's scale arithmetic on MXFP4's blocks, and split it against the 16-bit model of the NVFP4 pair at that rate, rounding in that format. As trained it serves \factThSLead{} nats relative to the 16-bit model, and its placement ratio for weight rounding is \factThSRhoB{} (NVFP4: \factThRxRhoBBeforeMin{} to \factThRxRhoBBeforeMax). The rescaling changes \factThSScaleChangedPct\% of its block scales and leaves a first-order term of \factThSFoResidual{} nats and a placement ratio for weight rounding of \factThSRhoBPrime{} (NVFP4: \factThFoResidualMin{} to \factThFoResidualMax{} nats and \factThRxRhoBPrimeBeforeMin{} to \factThRxRhoBPrimeBeforeMax). Balance, placement and the net are positive, as in the seven short NVFP4 pairs. Placement (\factThSPlacement{} nats) lies within the nine NVFP4 pairs' range, and the net (\factThSNet) and the price (\factThSPrice) within the seven short pairs' ranges. Balance (\factThSBalance{} nats) lies above the nine pairs' range (\factThDecBalanceMin{} to \factThDecBalanceMax), but as a share of the 16-bit model's penalty, which is larger on blocks of 32, it is \factThSBalanceSharePct\% (NVFP4: \factThDecBalanceShareMin\% to \factThDecBalanceShareMax\%).

%% file: table-decomp.tex
\begin{tabular}{llrrrrrrrr}
\toprule
Size & Seed & Tokens per param. & $D$, 4M tokens & $D$ & Balance & Cost & Gain & Net & Placement \\
\midrule
322M & 0 & 5 & $-$0.0117 & $-$0.0105 & 0.0135 & 0.0202 & 0.0098 & $+$0.0105 & 0.0074 \\
114M & 0 & 9 & $-$0.0082 & $-$0.0084 & 0.0109 & 0.0285 & 0.0138 & $+$0.0147 & 0.0122 \\
114M & 1 & 9 & $+$0.0054 & $+$0.0105 & 0.0104 & 0.0474 & 0.0154 & $+$0.0320 & 0.0111 \\
114M & 2 & 9 & $-$0.0001 & $+$0.0039 & 0.0086 & 0.0370 & 0.0132 & $+$0.0238 & 0.0113 \\
48M & 0 & 20 & $-$0.0072 & $-$0.0138 & 0.0146 & 0.0401 & 0.0201 & $+$0.0202 & 0.0194 \\
48M & 1 & 20 & $-$0.0066 & $-$0.0026 & 0.0101 & 0.0493 & 0.0256 & $+$0.0237 & 0.0162 \\
48M & 2 & 20 & $+$0.0023 & $+$0.0051 & 0.0129 & 0.0612 & 0.0262 & $+$0.0350 & 0.0170 \\
48M & 0 & 60 (2$\times10^{-3}$) & $-$0.0333 & $-$0.0298 & 0.0245 & 0.0551 & 0.0413 & $+$0.0140 & 0.0193 \\
48M & 0 & 60 (4$\times10^{-3}$) & $-$0.0462 & $-$0.0488 & 0.0257 & 0.0410 & 0.0459 & $-$0.0049 & 0.0181 \\
\midrule
\multicolumn{10}{l}{\emph{Constant-scale rule}} \\
322M & 0 & 5 & $+$0.0003 & $-$0.0005 & 0.0135 & 0.0302 & 0.0111 & $+$0.0192 & 0.0063 \\
114M & 0 & 9 & $+$0.0044 & $+$0.0034 & 0.0109 & 0.0377 & 0.0142 & $+$0.0236 & 0.0092 \\
114M & 1 & 9 & $+$0.0107 & $+$0.0106 & 0.0104 & 0.0477 & 0.0157 & $+$0.0322 & 0.0112 \\
114M & 2 & 9 & $+$0.0022 & $+$0.0034 & 0.0086 & 0.0354 & 0.0137 & $+$0.0217 & 0.0097 \\
48M & 0 & 20 & $+$0.0033 & $+$0.0026 & 0.0146 & 0.0576 & 0.0236 & $+$0.0340 & 0.0169 \\
48M & 1 & 20 & $+$0.0071 & $+$0.0074 & 0.0101 & 0.0624 & 0.0276 & $+$0.0347 & 0.0172 \\
48M & 2 & 20 & $+$0.0081 & $+$0.0111 & 0.0129 & 0.0684 & 0.0286 & $+$0.0397 & 0.0158 \\
\bottomrule
\end{tabular}

%% file: app-routes.tex
\section{The Routes as Trained}
\label{app:routes}

This appendix gives the details behind Section~\ref{sec:astrained}.

\paragraph{Backward rules.}
Besides the scale-gradient and constant-scale rules of Section~\ref{sec:setup}, two rules appear among the format-trained models of Figure~\ref{fig:parts}c. The \emph{unrounded-operand rule} computes the backward products from the unrounded operands, $dX=dY\,W$ and $dW=dY^{\top}X$. The \emph{diagonal rule} keeps, of the scale-gradient rule's sum $\langle g,Q(z)-z\rangle$ over the block, only the residual of the element that sets the scale, which is the element-wise derivative of \citet{hu2025fp4design}. In the scale-gradient rule, the derivative of each rounded element with respect to the scale, $\rho(s^{-1}z_j)-s^{-1}z_j$, is, for an element inside the grid's range, the step-size gradient of LSQ~\citep{esser2020lsq}, which learns $s$ as a parameter; here $s$ is computed from the block, so the sum over the block goes to the element that sets it.

\paragraph{The tie at 5 to 20 tokens per parameter.}
The differences of the \factWsPoolN{} pairs run from \factWsDMin{} to \factWsDMax{} nats, with mean \factWsPoolMean{} and standard deviation \factWsPoolSd{} ($t$ = \factWsPoolT, $p=\factWsPoolP$, two-sided; 95\% interval of the mean \factWsPoolCiLo{} to \factWsPoolCiHi). The 90\% interval, \factWsPoolCiNinetyLo{} to \factWsPoolCiNinetyHi, lies inside $\pm$\factWsPoolEqMargin{} nats, a margin we chose after seeing the data, so two one-sided tests put the mean difference within \factWsPoolEqMargin{} nats of zero ($p=\factWsPoolEqP$); the eight pairs cannot exclude a mean difference anywhere in that interval. The rates were chosen on seed 0, whose three pairs give the three most negative differences (mean \factWsSeedZeroMean); the \factWsOtherSeedsN{} pairs of seeds 1 and 2 give mean \factWsOtherSeedsMean{} ($p=\factWsOtherSeedsP$). Without the 322M pair of seed 1 the mean is \factWsDropMean{} ($p=\factWsDropP$). In every pair the format-trained model's penalty is \factWsPenShareMin\% to \factWsPenShareMax\% of the 16-bit model's, smaller by \factWsPenDropMin{} to \factWsPenDropMax{} nats, and its unrounded loss is higher by \factWsCleanGapMin{} to \factWsCleanGapMax{} nats. A single pair cannot separate the routes at this scale: two runs of one 48M 16-bit setting, with the same code, seed and micro-batch on two hosts, serve \factWsRerunFortyEightM{} nats apart, and at 48M the format-trained route's three seeds, trained on one GPU model at one micro-batch, spread over \factWsFortyEightMSpreadB{} nats.

\paragraph{The constant-scale rule.}
For \factWsChainN{} of the eight pairs, all but 322M seed 1, we also trained the format-trained model with the constant-scale rule at the same rate. Rounding afterwards then serves the lower loss in each of them, by \factWsChainDMin{} to \factWsChainDMax{} nats and \factWsChainMean{} on average ($t=\factWsChainT$, $p=\factWsChainP$, two-sided; 95\% interval \factWsChainCiLo{} to \factWsChainCiHi). The scale gradient lowers the format-trained model's served loss in each of the seven pairs, by \factWsScaleGainMean{} nats on average ($p=\factWsScaleGainP$; in \factWsScaleGainMatchedN{} of them the two format-trained runs share GPU model and micro-batch).

\paragraph{GPTQ.}
We rounded the weights of the 16-bit model of each of the eight pairs by GPTQ~\citep{frantar2023gptq} adapted to NVFP4 blocks, with the inputs rounded as in the pairs, and served the format-trained model rounded to nearest; each model is calibrated on 128 windows of the training data that it was not trained on, and all values in this paragraph come from one evaluation. GPTQ lowers the 16-bit model's served loss by \factWsGqGainAMin{} to \factWsGqGainAMax{} nats, and rounding afterwards then serves the lower loss in \factWsGqNAAhead{} of the \factWsPoolN{} pairs, by \factWsGqMean{} nats on average ($t=\factWsGqT$, $p=\factWsGqP$, two-sided; 95\% interval \factWsGqCiLo{} to \factWsGqCiHi); the exception is 322M seed 0. GPTQ raises the format-trained model's served loss in every pair, by \factWsGqLossBMin{} to \factWsGqLossBMax{} nats, so with GPTQ on both models rounding afterwards is ahead in all eight pairs, by \factWsGqBothMean{} on average ($p=\factWsGqBothP$). At 60 tokens per parameter and $4\times10^{-3}$, GPTQ lowers the 16-bit model's served loss by \factThGqLongGainA{} nats and raises the format-trained model's by \factThGqLongLossB; the format-trained model rounded to nearest stays ahead of the 16-bit model with GPTQ by \factThGqLongDMag{} nats.

%% file: app-related.tex
\section{Further Related Work}
\label{app:related}
This appendix gives the readings behind the direct comparisons named in Section~\ref{sec:intro} and adds work that the main text does not cite.

\paragraph{Direct comparisons.}
Quartet~\citep{panferov2025quartet} compares its fully quantized MXFP4 training with QuaRot~\citep{ashkboos2024quarot}, a rotation-based post-training method, with weights rounded by GPTQ calibrated on 128 training samples, on a 7B model: perplexity \tnum{17.77} against \tnum{18.19}. \citet{vlassis2025} report 4-bit integer post-training rounding and quantization-aware training from 50M to 1.5B on unmatched checkpoints; training is ahead on those checkpoints by more than a nat (test loss \tnum{3.757} against \tnum{5.445} at 50M and \tnum{2.655} against \tnum{3.769} at 1.5B with AdamW). Their learning rate is tuned: they ``sweep over eight different learning rate values and fully train each model--optimizer pair to find the optimal learning rate'' in 16 bits and train under the format with those settings. Their trained route uses QuEST, which ``applies the Hadamard transform to both the inputs and weights of linear layers, followed by the selection of an optimal clipping ratio to minimize MSE before quantization'', while their rounded route normalizes each row by its largest magnitude and rounds to nearest. For NVFP4 in post-training, QATFactory~\citep{xu2026qatfactory} trains one 8B base model by reinforcement learning in 16 bits and with NVFP4 rounding in the forward pass: rounded afterwards, the 16-bit model reaches a mean accuracy of 48.1\% on five reasoning benchmarks, against 50.8\% for the model trained under the format and 52.1\% for the 16-bit model unrounded. \citet{chitsaz2024exploring} train GPT-2 small (124M) with integer weights quantized from scratch and quantize their 16-bit baseline after training, all at one learning rate chosen ``without hyperparameter tuning'': with 4-bit weights, WikiText-103 perplexity is \tnum{55.50} trained from scratch against \tnum{98.39} for the better of two post-training variants (baseline \tnum{39.94}). ParetoQ~\citep{liu2025paretoq} splits a fixed budget of 100B tokens for a 125M model between full-precision training and quantization-aware training, from training under the format from scratch to rounding afterwards, for integer weights of 1.58 to 4 bits, with different peak learning rates ($2.5\times10^{-3}$ for full-precision training, $10^{-4}$ for quantized training), batch sizes and weight decay at the two ends, and measures zero-shot accuracy: in ParetoQ's Figure~2 rounding afterwards is ahead of training from scratch at 3 and 4 bits and behind training from scratch at 2 bits and below, and ending with about a tenth of the budget in quantization-aware training beats both routes. In reinforcement learning of a 35B mixture-of-experts model, TRACE~\citep{wang2026trace} trains with FP4 weights, activations and key-value cache in the rollouts and reaches a mean of 75.3 on four reasoning and coding benchmarks, against 70.4 to 71.4 for training in BF16 and rounding afterwards to nearest, with Four Over Six or with H-Scale, and 74.9 for the BF16 model unrounded; plain quantization-aware training with the same FP4 rollouts reaches 59.6 in the same paper's Table~1, so in that comparison it is the method, not training under the format by itself, that is ahead. For a 5B video-generation model trained from a pretrained base, LongLive-2.0 reports a total VBench score of 84.51 for its row labeled NVFP4 pre-trained, against 84.04 for rounding the BF16 model afterwards and 85.06 for the BF16 model, with the semantic sub-score in the other order (76.81 against 77.15)~\citep{chen2026longlive}.

\paragraph{Comparisons and routes in between.}
The Spectra suite trains 16-bit and ternary language models on the same data and ``includes FloatLMs, the corresponding QuantLMs at 3, 4, 6, and 8 bits, and ternary LLMs (TriLMs)''~\citep{kaushal2024spectra}; its trained and its rounded models are served in different formats, so it does not compare the two routes into one format. \citet{kim2026} train a model of 430M non-embedding parameters with NVFP4 in the forward pass only, in the backward pass only and in both passes, and find the forward pass ``generally more sensitive''; the authors do not round a 16-bit model afterwards. Chmiel et al.\ end NVFP4 training with a phase whose forward pass stays in FP4 while the backward pass is in BF16~\citep{chmiel2025fp4}; Dremov et al.\ follow full-precision training with quantization-aware training and find that the best share of the latter grows with compute, for integer formats~\citep{dremov2026compute}; and \citet{xin2026qad} recover the accuracy of NVFP4-rounded post-trained models by distillation from the 16-bit model, a third route that starts from the trained model. On pretrained instruction-tuned models, MR-GPTQ~\citep{egiazarian2026bridging} compares post-training methods with this third route, by distillation on a tenth of an instruction dataset, and reports: ``For NVFP4, standard GPTQ provides the highest recoveries on average, although RTN and MR-GPTQ are also competitive, with QAT only providing very limited benefits. For MXFP4, MR-GPTQ provides the best recovery among PTQ methods, while QAT consistently reduces the gap to full precision.'' Further loss laws, for the growth of post-training degradation~\citep{ouyang2024} and for training in floating-point formats of several widths~\citep{sun2025}, do not show the two routes on matched models either.

\paragraph{Loss as the only measure.}
\citet{lu2026rare} show that models with matched loss can differ in how fast they acquire rare facts under 4-bit training. We measure loss only.

\paragraph{Another account of the lead.}
\citet{xu2024difficulty} find that, under the same data, post-training quantization by local error minimization ``nearly always fared worse'' than quantization-aware fine-tuning at low integer precision, and explain it by local losses misaligned with the global one, an account of the lead of quantization-aware training other than a function that tolerates rounding.

\paragraph{The gradient of a block scale.}
\citet{hu2025fp4design} derive the gradient of an absolute-maximum scale as a single entry per block; \citet{yi2026canonq} derive a rank-one correction for an energy normalizer; and NVIDIA's Model Optimizer learns NVFP4's weight-block scales as parameters with LSQ's step-size gradient~\citep{esser2020lsq,nvidia2026scalelearning}. The scale-gradient rule we use is of this kind.

%% file: references.bib
@misc{nvidia2025pretraining,
  author        = {{NVIDIA} and Felix Abecassis and Anjulie Agrusa and Dong Ahn and Jonah Alben and Stefania Alborghetti and Michael Andersch and Sivakumar Arayandi and Alexis Bjorlin and Aaron Blakeman and Evan Briones and Ian Buck and Bryan Catanzaro and Muya Chang and Jinhang Choi and Mike Chrzanowski and Eric Chung and Victor Cui and Steve Dai and Bita Darvish Rouhani and Carlo del Mundo and Deena Donia and Burc Eryilmaz and Henry Estela and Abhinav Goel and Oleg Goncharov and Yugi Guvvala and Robert Hesse and Russell Hewett and Herbert Hum and Ujval Kapasi and Brucek Khailany and Mikail Khona and Nick Knight and Alex Kondratenko and Ronny Krashinsky and Ben Lanir and Simon Layton and Michael Lightstone and Daniel Lo and Paulius Micikevicius and Asit Mishra and Tim Moon and Deepak Narayanan and Chao Ni and Abhijit Paithankar and Satish Pasumarthi and Ankit Patel and Mostofa Patwary and Ashwin Poojary and Gargi Prasad and Sweta Priyadarshi and Yigong Qin and Xiaowei Ren and Oleg Rybakov and Charbel Sakr and Sanjeev Satheesh and Stas Sergienko and Pasha Shamis and Kirthi Shankar and Nishant Sharma and Mohammad Shoeybi and Michael Siu and Misha Smelyanskiy and Darko Stosic and Dusan Stosic and Bor-Yiing Su and Frank Sun and Nima Tajbakhsh and Shelby Thomas and Przemek Tredak and Evgeny Tsykunov and Gandhi Vaithilingam and Aditya Vavre and Rangharajan Venkatesan and Roger Waleffe and Qiyu Wan and Hexin Wang and Mengdi Wang and Lizzie Wei and Hao Wu and Evan Wu and Keith Wyss and Ning Xu and Jinze Xue and Charlene Yang and Yujia Zhai and Ruoxi Zhang and Jingyang Zhu and Zhongbo Zhu},
  title         = {Pretraining Large Language Models with {NVFP4}},
  year          = {2025},
  month         = sep,
  eprint        = {2509.25149},
  archivePrefix = {arXiv},
  primaryClass  = {cs.CL},
  doi           = {10.48550/arXiv.2509.25149},
  howpublished = {arXiv:2509.25149}
}

@inproceedings{kumar2024scaling,
  author        = {Tanishq Kumar and Zachary Ankner and Benjamin F. Spector and Blake Bordelon and Niklas Muennighoff and Mansheej Paul and Cengiz Pehlevan and Christopher R{\'e} and Aditi Raghunathan},
  title         = {Scaling Laws for Precision},
  booktitle     = {International Conference on Learning Representations (ICLR 2025)},
  year          = {2025},
  pages         = {71833--71864},
  url           = {https://proceedings.iclr.cc/paper_files/paper/2025/hash/b2cac94f82928a85055987d9fd44753f-Abstract-Conference.html},
  eprint        = {2411.04330},
  archivePrefix = {arXiv},
  primaryClass  = {cs.LG}
}

@inproceedings{panferov2025quartet,
  author        = {Roberto L. Castro and Andrei Panferov and Soroush Tabesh and Oliver Sieberling and Jiale Chen and Mahdi Nikdan and Saleh Ashkboos and Dan Alistarh},
  title         = {Quartet: Native {FP4} Training Can Be Optimal for Large Language Models},
  booktitle     = {Advances in Neural Information Processing Systems 38 (NeurIPS 2025)},
  publisher     = {Curran Associates, Inc.},
  year          = {2025},
  pages         = {43552--43572},
  doi           = {10.52202/085713-1449},
  eprint        = {2505.14669},
  archivePrefix = {arXiv},
  primaryClass  = {cs.LG}
}

@inproceedings{vlassis2025,
  author        = {Georgios Vlassis and Saleh Ashkboos and Alexandra Volkova and Torsten Hoefler and Dan Alistarh},
  title         = {Beyond Outliers: A Study of Optimizers Under Quantization},
  booktitle     = {International Conference on Learning Representations (ICLR 2026)},
  year          = {2026},
  pages         = {95294--95313},
  url           = {https://proceedings.iclr.cc/paper_files/paper/2026/hash/99ac2e91bacb6102a524464dae107bb3-Abstract-Conference.html},
  eprint        = {2509.23500},
  archivePrefix = {arXiv},
  primaryClass  = {cs.LG}
}

@inproceedings{chen2025scaling,
  author        = {Mengzhao Chen and Chaoyi Zhang and Jing Liu and Yutao Zeng and Zeyue Xue and Zhiheng Liu and Yunshui Li and Jin Ma and Jie Huang and Xun Zhou and Ping Luo},
  title         = {Scaling Law for Quantization-Aware Training},
  booktitle     = {Proceedings of the 43rd International Conference on Machine Learning},
  series        = {Proceedings of Machine Learning Research},
  volume        = {306},
  publisher     = {PMLR},
  year          = {2026},
  pages         = {18317--18336},
  url           = {https://proceedings.mlr.press/v306/chen26gl.html},
  eprint        = {2505.14302},
  archivePrefix = {arXiv},
  primaryClass  = {cs.LG}
}

@inproceedings{ouyang2024,
  author        = {Xu Ouyang and Tao Ge and Thomas Hartvigsen and Zhisong Zhang and Haitao Mi and Dong Yu},
  title         = {Low-Bit Quantization Favors Undertrained {LLMs}},
  booktitle     = {Proceedings of the 63rd Annual Meeting of the Association for Computational Linguistics (Volume 1: Long Papers)},
  publisher     = {Association for Computational Linguistics},
  year          = {2025},
  pages         = {32338--32348},
  doi           = {10.18653/v1/2025.acl-long.1555},
  eprint        = {2411.17691},
  archivePrefix = {arXiv},
  primaryClass  = {cs.LG}
}

@inproceedings{sun2025,
  author        = {Xingwu Sun and Shuaipeng Li and Ruobing Xie and Weidong Han and Kan Wu and Zhen Yang and Yixing Li and An Wang and Shuai Li and Jinbao Xue and Yu Cheng and Yangyu Tao and Zhanhui Kang and Cheng-Zhong Xu and Di Wang and Jie Jiang},
  title         = {Scaling Laws for Floating-Point Quantization Training},
  booktitle     = {Proceedings of the 42nd International Conference on Machine Learning},
  series        = {Proceedings of Machine Learning Research},
  volume        = {267},
  publisher     = {PMLR},
  year          = {2025},
  pages         = {57544--57570},
  url           = {https://proceedings.mlr.press/v267/sun25j.html},
  eprint        = {2501.02423},
  archivePrefix = {arXiv},
  primaryClass  = {cs.LG}
}

@misc{kim2026,
  author        = {Jinuk Kim and Rajarshi Saha and Muhammed Fatih Balin and Youngsuk Park},
  title         = {Mixed Precision Scaling Laws for Quantized Pretraining},
  year          = {2026},
  month         = oct,
  eprint        = {2610.17637},
  archivePrefix = {arXiv},
  primaryClass  = {cs.LG},
  doi           = {10.48550/arXiv.2610.17637},
  howpublished = {arXiv:2610.17637}
}

@misc{lu2026rare,
  author        = {Chang Lu and Mengjiao Zhang},
  title         = {What the Loss Curve Misses: {FP4} Pretraining Slows the Acquisition of Rare Facts},
  year          = {2026},
  month         = nov,
  eprint        = {2611.12832},
  archivePrefix = {arXiv},
  primaryClass  = {cs.LG},
  doi           = {10.48550/arXiv.2611.12832},
  howpublished = {arXiv:2611.12832}
}

@misc{yang2024qwen2,
  author        = {An Yang and Baosong Yang and Binyuan Hui and Bo Zheng and Bowen Yu and Chang Zhou and Chengpeng Li and Chengyuan Li and Dayiheng Liu and Fei Huang and Guanting Dong and Haoran Wei and Huan Lin and Jialong Tang and Jialin Wang and Jian Yang and Jianhong Tu and Jianwei Zhang and Jianxin Ma and Jianxin Yang and Jin Xu and Jingren Zhou and Jinze Bai and Jinzheng He and Junyang Lin and Kai Dang and Keming Lu and Keqin Chen and Kexin Yang and Mei Li and Mingfeng Xue and Na Ni and Pei Zhang and Peng Wang and Ru Peng and Rui Men and Ruize Gao and Runji Lin and Shijie Wang and Shuai Bai and Sinan Tan and Tianhang Zhu and Tianhao Li and Tianyu Liu and Wenbin Ge and Xiaodong Deng and Xiaohuan Zhou and Xingzhang Ren and Xinyu Zhang and Xipin Wei and Xuancheng Ren and Xuejing Liu and Yang Fan and Yang Yao and Yichang Zhang and Yu Wan and Yunfei Chu and Yuqiong Liu and Zeyu Cui and Zhenru Zhang and Zhifang Guo and Zhihao Fan},
  title         = {{Qwen2} Technical Report},
  year          = {2024},
  month         = jul,
  eprint        = {2407.10671},
  archivePrefix = {arXiv},
  primaryClass  = {cs.CL},
  doi           = {10.48550/arXiv.2407.10671},
  howpublished = {arXiv:2407.10671}
}

@inproceedings{penedo2024fineweb,
  author        = {Guilherme Penedo and Hynek Kydl{\'\i}{\v{c}}ek and Loubna Ben Allal and Anton Lozhkov and Margaret Mitchell and Colin Raffel and Leandro von Werra and Thomas Wolf},
  title         = {The {FineWeb} Datasets: Decanting the Web for the Finest Text Data at Scale},
  booktitle     = {Advances in Neural Information Processing Systems 37 (NeurIPS 2024), Datasets and Benchmarks Track},
  publisher     = {Curran Associates, Inc.},
  year          = {2024},
  pages         = {30811--30849},
  doi           = {10.52202/079017-0970},
  eprint        = {2406.17557},
  archivePrefix = {arXiv},
  primaryClass  = {cs.CL}
}

@inproceedings{loshchilov2019adamw,
  author    = {Ilya Loshchilov and Frank Hutter},
  title     = {Decoupled Weight Decay Regularization},
  booktitle = {International Conference on Learning Representations (ICLR 2019)},
  year      = {2019},
  url       = {https://openreview.net/forum?id=Bkg6RiCqY7}
}

@techreport{radford2019gpt2,
  author       = {Alec Radford and Jeffrey Wu and Rewon Child and David Luan and Dario Amodei and Ilya Sutskever},
  title        = {Language Models are Unsupervised Multitask Learners},
  institution  = {OpenAI},
  year         = {2019},
  url          = {https://cdn.openai.com/better-language-models/language_models_are_unsupervised_multitask_learners.pdf},
  urldate      = {2026-11-19},
  lastaccessed = {November 19, 2026}
}

@misc{xu2026qatfactory,
  author = {Xu, Weili and Li, Jisen and Jian, Yuqing and Li, Chenxi and Sha, Zhizhou and Yu, Yifan and Wu, Qingyang and Xu, Chenfeng and Zhou, Zhongzhu and Zhang, Tianyi and Athiwaratkun, Ben},
  title = {{QATFactory}: A Versatile, Deployment-Aligned Framework for Quantization-aware Training and Distillation of {LLMs}},
  year = {2026},
  howpublished = {arXiv:2609.39223},
  doi = {10.48550/arXiv.2609.39223}
}

@misc{xin2026qad,
  author = {Xin, Meng and Priyadarshi, Sweta and Xin, Jingyu and Kartal, Bilal and Vavre, Aditya and Thekkumpate, Asma Kuriparambil and Chen, Zijia and Mahabaleshwarkar, Ameya Sunil and Shahaf, Ido and Bercovich, Akhiad and Patel, Kinjal and Velury, Suguna Varshini and Luo, Chenjie and Cheng, Zhiyu and Chen, Jenny and Yu, Chen-Han and Ping, Wei and Rybakov, Oleg and Tajbakhsh, Nima and Olabiyi, Oluwatobi and Stosic, Dusan and Wu, Di and Han, Song and Chung, Eric and Sreenivas, Sharath Turuvekere and Catanzaro, Bryan and Suhara, Yoshi and Blankevoort, Tijmen and Mao, Huizi},
  title = {Quantization-Aware Distillation for {NVFP4} Inference Accuracy Recovery},
  year = {2026},
  howpublished = {arXiv:2601.20088},
  doi = {10.48550/arXiv.2601.20088}
}

@inproceedings{egiazarian2026bridging,
  author = {Egiazarian, Vage and Castro, Roberto L. and Kuznedelev, Denis and Panferov, Andrei and Kurtic, Eldar and Pandit, Shubhra and Marques, Alexandre and Kurtz, Mark and Ashkboos, Saleh and Hoefler, Torsten and Alistarh, Dan},
  title = {Bridging the Gap Between Promise and Performance for Microscaling {FP4} Quantization},
  year = {2026},
  doi = {10.48550/arXiv.2509.23202},
  booktitle = {International Conference on Learning Representations (ICLR)}
}

@misc{chmiel2025fp4,
  author = {Chmiel, Brian and Fishman, Maxim and Banner, Ron and Soudry, Daniel},
  title = {{FP4} All the Way: Fully Quantized Training of {LLMs}},
  year = {2025},
  howpublished = {arXiv:2505.19115},
  doi = {10.48550/arXiv.2505.19115}
}

@inproceedings{dremov2026compute,
  author = {Dremov, Aleksandr and Grangier, David and Katharopoulos, Angelos and Hannun, Awni},
  title = {Compute-Optimal Quantization-Aware Training},
  year = {2026},
  doi = {10.48550/arXiv.2509.22935},
  booktitle = {International Conference on Learning Representations (ICLR)}
}

@inproceedings{frantar2023gptq,
  author    = {Elias Frantar and Saleh Ashkboos and Torsten Hoefler and Dan Alistarh},
  title     = {{GPTQ}: Accurate Post-Training Quantization for Generative Pre-trained Transformers},
  booktitle = {International Conference on Learning Representations (ICLR)},
  year      = {2023},
  eprint    = {2210.17323},
  archivePrefix = {arXiv}
}

@inproceedings{liu2025paretoq,
  author    = {Zechun Liu and Changsheng Zhao and Hanxian Huang and Sijia Chen and Jing Zhang and Jiawei Zhao and Scott Roy and Lisa Jin and Yunyang Xiong and Yangyang Shi and Lin Xiao and Yuandong Tian and Bilge Soran and Raghuraman Krishnamoorthi and Tijmen Blankevoort and Vikas Chandra},
  title     = {{ParetoQ}: Improving Scaling Laws in Extremely Low-bit {LLM} Quantization},
  booktitle = {Advances in Neural Information Processing Systems (NeurIPS)},
  year      = {2025},
  eprint    = {2502.02631},
  archivePrefix = {arXiv}
}

@misc{wang2026trace,
  author        = {Xin Wang and Hao Yu and Zhengyang Zhuge and Bochao Mao and Zheng Li and Junda Feng and Yuyan Luo and Yi Zhang and Yizhong Cao and Mi Zhang and Dayiheng Liu and Jianwei Zhang},
  title         = {{TRACE}: Rollout-Guided Quantization-Aware Training for {FP4} Reinforcement Learning of {MoE} Language Models},
  year          = {2026},
  eprint        = {2610.07767},
  archivePrefix = {arXiv},
  primaryClass  = {cs.LG},
  howpublished = {arXiv:2610.07767}
}

@misc{xu2026shadow,
  author        = {Sheng-An Xu and Hanyang Li and Jianhao Ma and Ying Cui},
  title         = {Beyond Shadow Weights: Quantization-Aware Training as Quantized-Endpoint Descent},
  year          = {2026},
  eprint        = {2609.21834},
  archivePrefix = {arXiv},
  howpublished = {arXiv:2609.21834}
}

@inproceedings{ashkboos2024quarot,
  author    = {Saleh Ashkboos and Amirkeivan Mohtashami and Maximilian L. Croci and Bo Li and Pashmina Cameron and Martin Jaggi and Dan Alistarh and Torsten Hoefler and James Hensman},
  title     = {{QuaRot}: Outlier-Free 4-Bit Inference in Rotated {LLMs}},
  booktitle = {Advances in Neural Information Processing Systems (NeurIPS)},
  year      = {2024},
  eprint    = {2404.00456},
  archivePrefix = {arXiv}
}

@misc{chitsaz2024exploring,
  author    = {Kamran Chitsaz and Quentin Fournier and Gon{\c{c}}alo Mordido and Sarath Chandar},
  title     = {Exploring Quantization for Efficient Pre-Training of Transformer Language Models},
  year      = {2024},
  eprint    = {2407.11722},
  archivePrefix = {arXiv},
  howpublished = {arXiv:2407.11722}
}

@misc{wang2023bitnet,
  author    = {Hongyu Wang and Shuming Ma and Li Dong and Shaohan Huang and Huaijie Wang and Lingxiao Ma and Fan Yang and Ruiping Wang and Yi Wu and Furu Wei},
  title     = {{BitNet}: Scaling 1-bit Transformers for Large Language Models},
  year      = {2023},
  eprint    = {2310.11453},
  archivePrefix = {arXiv},
  howpublished = {arXiv:2310.11453}
}

@inproceedings{chen2026tetrajetv2,
  author    = {Yuxiang Chen and Yifan Liu and Xiaoming Xu and Pengle Zhang and Michael Beyer and Martin Rapp and Jun Zhu and Jianfei Chen},
  title     = {{TetraJet-v2}: Accurate {NVFP4} Training for Large Language Models with Oscillation Suppression and Outlier Control},
  booktitle = {International Conference on Machine Learning (ICML)},
  year      = {2026},
  eprint    = {2510.27527},
  archivePrefix = {arXiv}
}

@misc{chen2026longlive,
  author    = {Yukang Chen and Luozhou Wang and Wei Huang and Shuai Yang and Bohan Zhang and Yicheng Xiao and Ruihang Chu and Weian Mao and Qixin Hu and Shaoteng Liu and Yuyang Zhao and Huizi Mao and Ying-Cong Chen and Enze Xie and Xiaojuan Qi and Song Han},
  title     = {{LongLive-2.0}: An {NVFP4} Parallel Infrastructure for Long Video Generation},
  year      = {2026},
  eprint    = {2605.18739},
  archivePrefix = {arXiv},
  howpublished = {arXiv:2605.18739}
}

@inproceedings{fan2021quantnoise,
  author    = {Angela Fan and Pierre Stock and Benjamin Graham and Edouard Grave and R{\'e}mi Gribonval and Herv{\'e} J{\'e}gou and Armand Joulin},
  title     = {Training with Quantization Noise for Extreme Model Compression},
  booktitle = {International Conference on Learning Representations (ICLR)},
  year      = {2021},
  eprint    = {2004.07320},
  archivePrefix = {arXiv}
}

@misc{kaushal2024spectra,
  author    = {Ayush Kaushal and Tejas Vaidhya and Arnab Kumar Mondal and Tejas Pandey and Aaryan Bhagat and Irina Rish},
  title     = {Spectra: Surprising Effectiveness of Pretraining Ternary Language Models at Scale},
  year      = {2024},
  eprint    = {2407.12327},
  archivePrefix = {arXiv},
  howpublished = {arXiv:2407.12327}
}

@inproceedings{xiao2023smoothquant,
  author = {Xiao, Guangxuan and Lin, Ji and Seznec, Mickael and Wu, Hao and Demouth, Julien and Han, Song},
  title = {{SmoothQuant}: Accurate and Efficient Post-Training Quantization for Large Language Models},
  booktitle = {Proceedings of the 40th International Conference on Machine Learning},
  series = {Proceedings of Machine Learning Research},
  volume = {202},
  pages = {38087--38099},
  publisher = {PMLR},
  year = {2023},
  url = {https://proceedings.mlr.press/v202/xiao23c.html}
}

@misc{yi2026canonq,
  author        = {Kai Yi and Tarek Elgamal and Sruthikesh Surineni and Vignesh Vivekraja and Soumyadeep Ghosh and Steven Li},
  title         = {Few Bits, One Law: Toward {W2A4KV2}},
  year          = {2026},
  eprint        = {2610.09202},
  archivePrefix = {arXiv},
  primaryClass  = {cs.AI},
  url           = {https://arxiv.org/abs/2610.09202}
}

@misc{hu2025fp4design,
  author        = {Robert Hu and Carlo Luschi and Paul Balanca},
  title         = {Elucidating the Design Space of {FP4} Training},
  year          = {2025},
  eprint        = {2509.17791},
  archivePrefix = {arXiv},
  primaryClass  = {cs.LG},
  url           = {https://arxiv.org/abs/2509.17791}
}

@inproceedings{esser2020lsq,
  author        = {Steven K. Esser and Jeffrey L. McKinstry and Deepika Bablani and Rathinakumar Appuswamy and Dharmendra S. Modha},
  title         = {Learned Step Size Quantization},
  booktitle     = {International Conference on Learning Representations (ICLR)},
  year          = {2020},
  eprint        = {1902.08153},
  archivePrefix = {arXiv},
  primaryClass  = {cs.LG},
  url           = {https://arxiv.org/abs/1902.08153}
}

@misc{nvidia2026scalelearning,
  author        = {{Model Optimizer Team}},
  title         = {Scale Learning: Training {NVFP4} Block Scales to Recover Accuracy},
  year          = {2026},
  month         = sep,
  howpublished  = {NVIDIA Model Optimizer documentation, announcement dated 16 September 2026},
  url           = {https://nvidia.github.io/Model-Optimizer/announcements/20260916-scale-learning.html}
}

@inproceedings{stock2019equinormalization,
  author = {Stock, Pierre and Graham, Benjamin and Gribonval, R{\'e}mi and J{\'e}gou, Herv{\'e}},
  title = {{Equi-normalization of Neural Networks}},
  year = {2019},
  doi = {10.48550/arXiv.1902.10416},
  booktitle = {International Conference on Learning Representations (ICLR)}
}

@article{ziyin2025noisebalance,
  author = {Ziyin, Liu and Li, Hongchao and Ueda, Masahito},
  title = {{Noise Balance and Stationary Distribution of Stochastic Gradient Descent}},
  year = {2025},
  doi = {10.48550/arXiv.2308.06671},
  journal = {Physical Review E},
  volume = {111},
  pages = {065303}
}

@misc{whalen2026kbbq,
  author = {Whalen, Lexington and Ito, Yuki and Sakamoto, Ryo},
  title = {{KBBQ: A Predictive Noise Law and the Limits of Spectrum Flattening in FP4 Quantization}},
  year = {2026},
  howpublished = {arXiv:2609.08135},
  doi = {10.48550/arXiv.2609.08135}
}

@misc{federici2026dissecting,
  author = {Federici, Marco and van Breugel, Boris and Whatmough, Paul and Nagel, Markus},
  title = {{Dissecting Quantization Error: A Concentration-Alignment Perspective}},
  year = {2026},
  howpublished = {arXiv:2603.04359},
  doi = {10.48550/arXiv.2603.04359}
}

@misc{shkolnik2020robust,
  author = {Shkolnik, Moran and Chmiel, Brian and Banner, Ron and Shomron, Gil and Nahshan, Yury and Bronstein, Alex and Weiser, Uri},
  title = {{Robust Quantization: One Model to Rule Them All}},
  year = {2020},
  howpublished = {arXiv:2002.07686},
  doi = {10.48550/arXiv.2002.07686}
}

@misc{terin2026scale,
  author = {Terin, Rodrigo Carmo},
  title = {{Scale redundancy and soft gauge fixing in positively homogeneous neural networks}},
  year = {2026},
  howpublished = {arXiv:2602.14729},
  doi = {10.48550/arXiv.2602.14729}
}

@article{wenshoj2025oscillations,
  author = {Wensh{\o}j, Jonathan and Pepin, Bob and Selvan, Raghavendra},
  title = {{Oscillations Make Neural Networks Robust to Quantization}},
  year = {2025},
  doi = {10.48550/arXiv.2502.00490},
  journal = {Transactions on Machine Learning Research}
}

@misc{park2022symmetry,
  author = {Park, Sein and Jang, Yeongsang and Park, Eunhyeok},
  title = {{Symmetry Regularization and Saturating Nonlinearity for Robust Quantization}},
  year = {2022},
  howpublished = {arXiv:2208.00338},
  doi = {10.48550/arXiv.2208.00338}
}

@misc{bendavid2026osfp4,
  author = {{Ben David}, Neriah and Meir, Ori and Ordentlich, Or},
  title = {{OSFP4: Joint Optimization of Diagonal Smoothing and Block Scales for NVFP4 Quantization}},
  year = {2026},
  howpublished = {arXiv:2610.08231},
  doi = {10.48550/arXiv.2610.08231}
}

@inproceedings{liu2023oscillationfree,
  author = {Liu, Shih-Yang and Liu, Zechun and Cheng, Kwang-Ting},
  title = {{Oscillation-free Quantization for Low-bit Vision Transformers}},
  year = {2023},
  doi = {10.48550/arXiv.2302.02210},
  booktitle = {International Conference on Machine Learning (ICML)}
}

@inproceedings{bento2026gaugequant,
  author = {Bento, Miguel P. and Seabra, Jo{\~a}o F.},
  title = {{GaugeQuant: Online Learning of Quantization-Optimal Bases from LLM Symmetries}},
  year = {2026},
  doi = {10.48550/arXiv.2607.20757},
  booktitle = {Symmetry and Geometry in Neural Representations Workshop (NeurReps) at NeurIPS}
}

@inproceedings{nagel2019dfq,
  author = {Nagel, Markus and van Baalen, Mart and Blankevoort, Tijmen and Welling, Max},
  title = {{Data-Free Quantization Through Weight Equalization and Bias Correction}},
  year = {2019},
  doi = {10.48550/arXiv.1906.04721},
  booktitle = {IEEE International Conference on Computer Vision (ICCV)}
}

@misc{counathe2026quasar,
  author = {Counathe, Vincent and Athiwaratkun, Ben and De Sa, Christopher and Zhang, Tianyi},
  title = {{QUASAR: Lowering the Loss Floor of Quantization-Aware Training with Loss-Aware Reconstruction}},
  year = {2026},
  howpublished = {arXiv:2608.13966},
  doi = {10.48550/arXiv.2608.13966}
}

@inproceedings{alizadeh2020gradient,
  author = {Alizadeh, Milad and Behboodi, Arash and van Baalen, Mart and Louizos, Christos and Blankevoort, Tijmen and Welling, Max},
  title = {{Gradient $\ell_1$ Regularization for Quantization Robustness}},
  year = {2020},
  doi = {10.48550/arXiv.2002.07520},
  booktitle = {International Conference on Learning Representations (ICLR)}
}

@misc{salmani2026dualquant,
  author = {Salmani, Mahsa and Sharify, Sayeh and Mostafa, Hesham},
  title = {{DualQuant: Dual-scale Calibration-free Weight-and-Activation Quantization for LLMs}},
  year = {2026},
  howpublished = {arXiv:2610.13767},
  doi = {10.48550/arXiv.2610.13767}
}

@misc{xu2024difficulty,
  author = {Xu, Zifei and Sharify, Sayeh and Yazar, Wanzin and Webb, Tristan and Wang, Xin},
  title = {{Understanding the Difficulty of Low-Precision Post-Training Quantization for LLMs}},
  year = {2024},
  howpublished = {arXiv:2410.14570},
  doi = {10.48550/arXiv.2410.14570}
}

@inproceedings{anonymous2026twist,
  title = {{Data-Adaptive Transforms Can Improve the Accuracy of Quantization-Aware Training}},
  author = {Anonymous},
  booktitle = {Submitted to The Fifteenth International Conference on Learning Representations},
  year = {2026},
  url = {https://openreview.net/forum?id=B89z3BkMJN},
  note = {under review}
}

@misc{stamate2026checkpoint,
  author = {Stamate, Armin and Aronow, Jacob},
  title = {{One Checkpoint for Every Quantizer: Format Lock-In and Zero-Drift Preparation of Open-Weight Releases}},
  year = {2026},
  month = nov,
  publisher = {Zenodo},
  doi = {10.5281/zenodo.24665150},
  url = {https://doi.org/10.5281/zenodo.24665150}
}
